%% file: main.tex
\documentclass[10pt,twocolumn,letterpaper]{article}

\usepackage[pagenumbers]{cvpr} 

\input{preamble}

\usepackage{listings}
\definecolor{cvprblue}{rgb}{0.21,0.49,0.74}
\usepackage[pagebackref,breaklinks,colorlinks,allcolors=cvprblue]{hyperref}

\def\confName{CVPR}
\def\confYear{2027}

\title{Agentic Video Motion Editing with Point Tracks}

\author{
    Cheng-De Fan$^{1}$
    \quad
    Mian-Heng Shan$^{1}$
    \quad
    Ming-Lun Lee$^{2}$
    \quad
    Kun-Ru Wu$^{1}$
    \\
    Yu-Chee Tseng$^{1}$
    \quad
    Yao-Chih Lee$^{3}$
    \quad
    Jia-Bin Huang$^{4}$
    \quad
     Yu-Lun Liu$^{1}$\vspace{0.5em}
    \normalsize\\
    \normalsize\centerline{$^1$Department of Computer Science, National Yang Ming Chiao Tung University}
    \normalsize\\
    \normalsize\centerline{$^2$University of Waterloo \quad $^3$Adobe Research \quad $^4$University of Maryland, College Park}
}

\begin{document}
\twocolumn[{%
\renewcommand\twocolumn[1][]{#1}%
\maketitle
\input{sec/teaser}
}]
\input{sec/0_abstract}
\input{sec/1_intro}

\input{sec/2_related}
\input{sec/3_method}
\input{sec/4_experiments}
\input{sec/5_conclusion}
{
    \small
    \bibliographystyle{ieeenat_fullname}
    \bibliography{main}
}

\appendix
\input{sec/X_suppl}


\end{document}

%% file: preamble.tex
\makeatletter
\renewcommand\paragraph{\@startsection{paragraph}{4}{\z@}{2.6ex \@plus .5ex \@minus .2ex}{-1em}{\normalfont\normalsize\bfseries}}
\makeatother

\usepackage{booktabs}
\usepackage{xurl}
\usepackage{multirow}
\usepackage{xspace}
\newcommand{\ours}{Ours\xspace}   
\newcommand{\best}[1]{\textbf{#1}}
\newcommand{\second}[1]{\underline{#1}}

%% file: sec/teaser.tex
\begin{center}
  \captionsetup{type=figure}
\vspace{-3mm}
  \includegraphics[width=\textwidth]{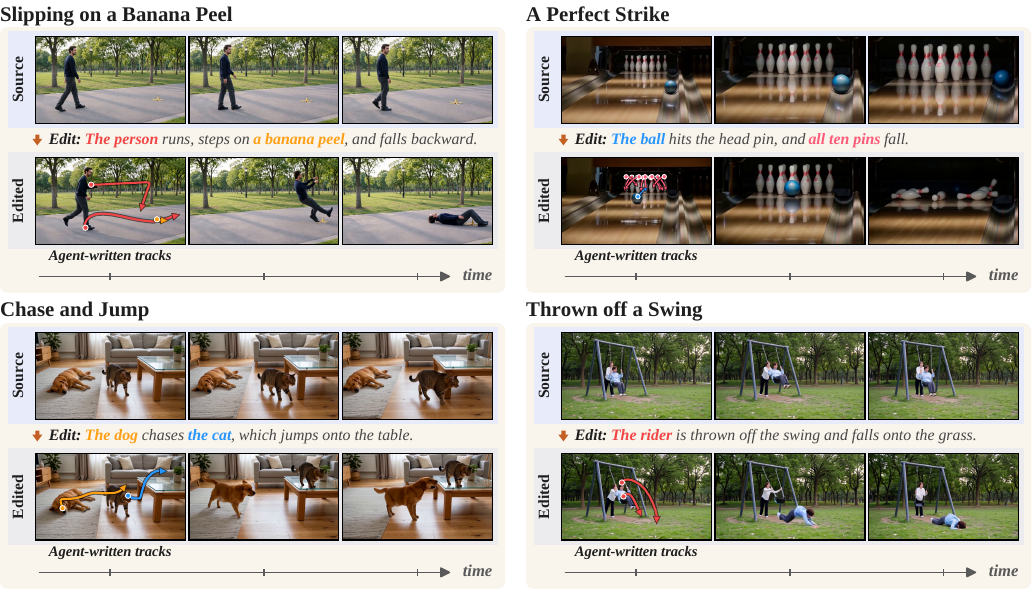}
  \captionof{figure}{
  \textbf{Text-driven video motion editing.}
  From a source video (\emph{Source}) and a text prompt (\emph{Edit}), our method changes the actions, interactions and physical events. It keeps the scene and the camera motion, \eg, the camera moving toward the pins in \emph{A Perfect Strike}.
The user draws no tracks: our coding agent writes them, and a track-conditioned video-to-video model turns them into the edited video (\emph{Edited}).
The first Edited frame shows these agent-written tracks in simplified form. Each track has the color of its entity in the prompt.
We abbreviate the prompts.
  }
  \label{fig:teaser}
\end{center}

%% file: sec/0_abstract.tex
\begin{abstract}
Many video edits change what happens rather than how things look: a pass should reach another player, or a ball should knock down all ten pins.
Such motion edits must change the actions and the events they cause while keeping the rest of the video intact. 
Yet existing instruction-based editors and video generation models struggle with these tasks.
We present an agentic framework for text-driven video motion editing.
First, a coding agent measures the motion of the source video as point tracks with vision tools and writes code that turns these source tracks into target tracks for the prompt.
We then use a track-conditioned video-to-video model to generate the edited video. 
The target tracks specify where each tracked point moves, so the model follows the edit instead of inferring it from text. The unchanged tracks preserve the rest of the scene.
Finally, a fresh session of the agent reviews the result and, if the user approves, revises the tracks.
Experiments on edits to actions, interactions, and physical events show that our method improves edit accuracy and preservation compared with open video editors and commercial video generation models.
Project page: \url{https://agentic-video-motion-editing.github.io/}
\end{abstract}

%% file: sec/1_intro.tex
\section{Introduction}
\label{sec:intro}

\begin{figure}[t]
  \centering
  \includegraphics[width=\linewidth]{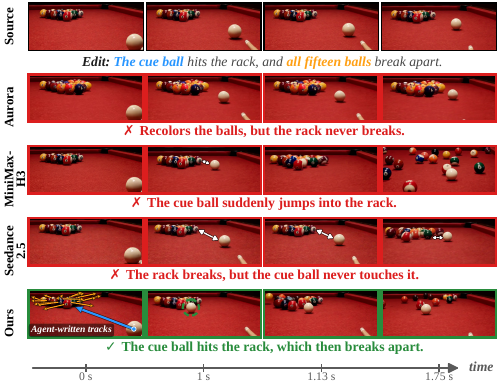}
  \caption{\textbf{Limitations of existing methods.}
  The rack should break only after the cue ball hits it. Each column shows the same moment in all rows.
  Aurora~\cite{aurora} recolors the balls, but the rack never breaks. In MiniMax-H3~\cite{minimaxh3}, the cue ball is still apart from the rack at 1\,s (white arrows) but inside it at 1.13\,s. In Seedance~2.5~\cite{seedance25}, the rack breaks although the cue ball never touches it (white arrows).
  In our result, the coding agent writes the target tracks (first frame, colored as in the prompt), and the cue ball hits the rack (green circle) before the rack breaks apart.
  We crop the frames around the rack.
  }
  \label{fig:motivation}
\end{figure}

Many video edits are about \emph{what happens} rather than how things look: a ball should knock down all ten pins,
a dog should chase a cat onto a table, or a person should slip on a banana peel
(\cref{fig:teaser}).
Such motion edits change what the entities do and the events that follow, while everything else in the video should remain unchanged: the background, camera motion, and the entities' appearance.

Existing methods often fail at this task (\cref{fig:motivation}).
Instruction-based video editors~\cite{videocof,aurora} learn mostly from edits that add, remove or replace objects or transfer style, so they tend to keep the source motion.
In contrast, recent video generation models that accept a reference video~\cite{minimaxh3,seedance25} can produce new motion. However, they regenerate the scene and drift from the source video. 
They may also get interactions or cause-and-effect wrong, \eg, a rack of pool balls breaks even though the cue ball never touches it.
Finally, trajectory-based editing methods~\cite{revideo,motionv2v,editbytrack} control motion precisely through point tracks, but the user must specify the target tracks by hand. Doing so is tedious for articulated bodies and very hard for physical interactions among many objects.

Point tracks themselves are an explicit condition: they specify where each tracked point should be in every frame. A track-conditioned video-to-video (V2V) model can therefore follow the edit directly instead of inferring it from text. In addition, the tracks that the edit leaves unchanged preserve the rest of the scene.
The missing piece is turning a text prompt into accurate tracks.
This conversion requires three steps: measuring the source motion precisely, reasoning about how the edit changes it (including contacts and physical consequences), and checking the result.
These three steps match the strengths of coding agents: they can measure with vision tools, build structured motion with code, and inspect their own output.

We therefore present an agentic framework for text-driven video motion
editing.
First, a coding agent (the \emph{trajectory agent}) measures the source motion as point tracks using SAM~3.1~\cite{sam3} and AllTracker~\cite{alltracker} and then writes code that turns them into target
tracks for the prompt.
Next, a track-conditioned V2V model generates the edited video from the source video and both sets of tracks.
Finally, a fresh session of the agent reviews the generated video and, if needed and approved by the user, revises the tracks.
As an extension for many colliding objects, we equip the agent with inverse graphics,
inspired by 4DCodeBench~\cite{fourdcodebench}. The agent reconstructs the scene in 3D, simulates the edit, and projects the result into tracks. The output therefore keeps the real appearance of the source video.

We evaluate our method on edits of actions, interactions, and physical events, where a vision-language model (VLM) judge rates it higher in edit accuracy and preservation than open video editors and commercial video generation models.
Ablations further show that the coding agent, its tools, and review \& revision each improve the results.

In summary, our contributions are:
\begin{itemize}
  \item We propose an agentic framework for text-driven video motion editing: a coding agent measures the source motion with vision tools and writes the edited motion as code.
  \item We introduce review \& revision: a fresh session of the agent diagnoses
  failures of the generated video and, with the user's approval, revises the target tracks.
  \item We demonstrate that our method carries out motion edits involving interactions and
  physical events that existing video editing and generation methods struggle with.
\end{itemize}

%% file: sec/2_related.tex
\section{Related Work}
\label{sec:related}

\paragraph{Video generation, editing and motion control.}
Diffusion and flow-matching models now generate realistic videos from text and images~\cite{vdm,imagenvideo,makeavideo,videoldm,svd,animatediff,lumiere,videocrafter2,latte,cogvideox,hunyuanvideo,ltxvideo,opensora,moviegen,wan,minimaxh3,seedance25}.
Built on such models, video editing methods invert and re-denoise the source video, propagate edited frames or features, or train on instruction--video pairs~\cite{gen1,dreamix,tuneavideo,fatezero,text2videozero,pix2video,tokenflow,rerender,videop2p,stablevideo,codef,narcan,flatten,instructvid2vid,insv2v,anyv2v,vace,senorita,videocof,aurora}. Most of them edit appearance, style or objects and keep the source motion.
Other methods control motion with explicit signals, such as drag and point trajectories~\cite{dragnuwa,draganything,motionctrl,tora,motioni2v,imageconductor,mofavideo,motionprompting,wanmove,ati,levitor,motionpro,magicmotion,trajattn,gwt}, bounding boxes~\cite{boximator,directavideo,trailblazer,peekaboo,sgi2v}, motion vectors and optical flow~\cite{videocomposer,gowiththeflow}, and camera poses~\cite{cameractrl,camco,recammaster,trajectorycrafter,gen3c}. Drag-based video control extends drag-based image editing~\cite{dragdiffusion}.
Closer to our task, motion editing and transfer methods change the motion of an existing video, taking the target motion from a reference video~\cite{motioneditor,videoswap,motiondirector,motionclone,dmt,dreammotion,motioninversion} or from user-specified point tracks~\cite{revideo,motionv2v,editbytrack}.
However, all of them need the target motion as input.
Language models can provide the target motion, but only at a coarse level: they plan bounding-box layouts, per-frame descriptions and coarse trajectories for video generation~\cite{lvd,videodirectorgpt,flowzero,freebloom,motimotion,motionagent}.

\vspace{-2mm}
\paragraph{Physics in video generation.}
Physical plausibility is a further challenge: benchmarks show that video models often violate physical laws and mimic training cases rather than learn the underlying physics~\cite{physion,videophy,videophy2,physicsiq,phygenbench,howfar,yocausal,physbench}, and a recent benchmark checks generated videos against the events that a program specifies~\cite{prowbench}.
These failures have motivated physical priors from language models~\cite{gpt4motion,phyt2v,vlipp} and from simulations of objects lifted from images or reconstructed as 3D assets~\cite{physgen,physanimator,physmotion,physgaussian,physdreamer,dreamphysics,phystwin,wonderplay,physctrl}.
Other work keeps an explicit scene representation, such as program-driven world states or G-buffers, and uses a video model as a generative renderer~\cite{programmableworldmodel,generativeworldrenderer}.
Closest to us, PSIVG~\cite{psivg} reconstructs and simulates the scene of a generated template video. In contrast, we reconstruct the real source video for editing.
Both approaches build on inverse graphics, a line of work that explains images with graphics and physics engines or programs~\cite{galileo,derender,deanimation,sdn,graphicsprograms,fourdcodebench,spectromotion}.

\vspace{-2mm}
\paragraph{Agents and visual programming.}
Large language models can use tools and act through code~\cite{react,toolformer,hugginggpt,visualchatgpt,mmreact,chameleon,codeaspolicies,codeact,voyager,autogen}, and coding agents now solve software tasks in a terminal~\cite{sweagent,openhands}.
In vision, language-model agents compose vision models through programs or tool calls to answer visual queries~\cite{visprog,vipergpt,visualsketchpad,videoagent}, write Blender or layout code that builds 3D scenes and assets~\cite{threedgpt,scenecraft,blenderalchemy,ll3m,infinidream,layoutgpt}, and plan generation and editing by calling generative tools~\cite{genartist,aurora,manga2animate}.
Agents also improve their outputs through self-feedback and tool-grounded critique~\cite{selfrefine,reflexion,critic,onefigureeverycanvas}, and language and multimodal models judge generated content~\cite{mtbench,mllmjudge,videoscore,vbench}.

%% file: sec/3_method.tex
\section{Method}
\label{sec:method}
\begin{figure*}[t]
  \centering
  \includegraphics[width=\textwidth]{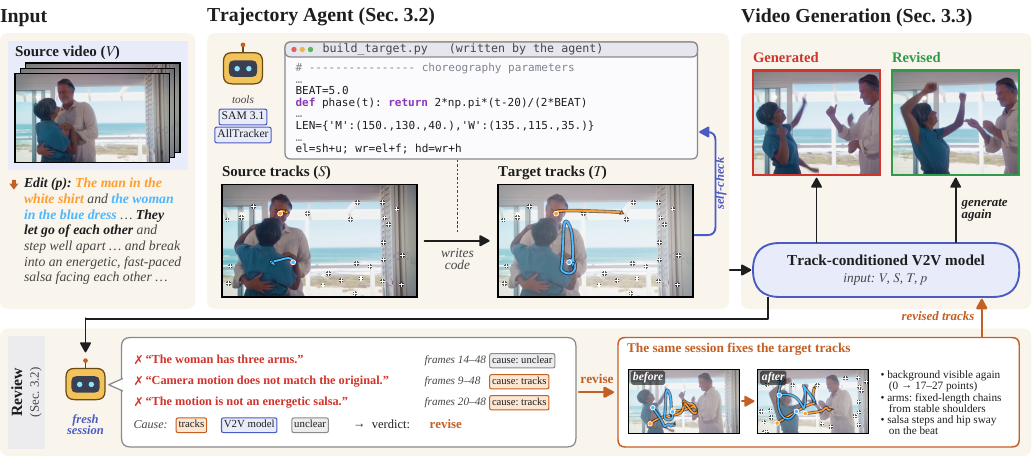}
  \caption{
  \textbf{Our pipeline.}
  Given a source video $V$ and a prompt $p$, the trajectory agent (a coding agent) measures the motion in $V$ with SAM~3.1 and AllTracker as source tracks $S$. It writes code that turns $S$ into target tracks $T$ for the prompt and checks $T$ by drawing the tracks on the frames (self-check).
  A track-conditioned video-to-video (V2V) model generates a video from $V$, $S$, $T$ and $p$ (Generated).
  A fresh session of the agent reviews this video, lists each problem with its frames and its likely cause (the tracks, the V2V model, or unclear), and returns \emph{accept} or \emph{revise}.
  For \emph{revise}, the user decides whether the same session fixes the target tracks. Here, the fix makes three changes (bottom right, before and after): it makes the background tracks visible again so that the camera pans as in the source, rebuilds the arms as fixed-length chains from the shoulders, and times the salsa steps to the beat. The V2V model then generates the revised video (Revised). We crop the frames, shorten the code, and simplify the tracks for illustration.
  }
  \label{fig:method}
\end{figure*}

Given a source video $V$ and a prompt $p$ that edits the motion or the events of the scene, we
generate an edited video $\hat{V}$ that carries out the edit and keeps everything else as in $V$.
As \cref{fig:method} shows, the trajectory agent measures the motion of $V$ as point tracks, writes target tracks for the edit, and reviews the generated result (\cref{sec:agent}). A track-conditioned V2V model then generates $\hat{V}$ (\cref{sec:generator}).
Before detailing both components, we review video diffusion models and define point tracks (\cref{sec:prelim}).

\subsection{Preliminaries}
\label{sec:prelim}

\paragraph{Video diffusion models.}
Modern video generation models such as Wan~\cite{wan} are latent diffusion models~\cite{ddpm,ldm}: a
variational autoencoder (VAE) encodes a video into a latent $z_0$, and a diffusion transformer (DiT)~\cite{dit} trained with flow matching~\cite{flowmatching,rectifiedflow} generates this latent.
For noise $\epsilon \sim \mathcal{N}(0, I)$ and noise level $\sigma \in [0, 1]$,
the noisy latent is $z_\sigma = (1 - \sigma)\, z_0 + \sigma \epsilon$, and the DiT $v_\theta$
predicts the velocity $\epsilon - z_0$:
\begin{equation}
  \mathcal{L} = \mathbb{E}_{z_0, \epsilon, \sigma}
  \left[ w(\sigma) \left\| v_\theta(z_\sigma, \sigma, c) - (\epsilon - z_0) \right\|_2^2 \right],
  \label{eq:fm}
\end{equation}
where $c$ is a condition and $w(\sigma)$ weights the noise levels.
At inference, the model integrates velocity from pure noise to a clean latent, and the VAE decodes it.

\vspace{-2mm}
\paragraph{Point tracks.}
We represent the motion of a video with $N$ point tracks over its $F$ frames.
Track $i$ follows one physical point and gives its image position $\mathbf{x}_i^t$ in frame $t$,
with flags for whether the point is localized (\emph{valid}) and unoccluded (\emph{visible}).
Foreground tracks lie on the moving entities, and background tracks on static scenery, where
they record the camera motion.
The \emph{source tracks} $S$ measure $V$, and the \emph{target tracks} $T$ give the same points
after the edit. A track-conditioned V2V model $G$ then generates the edited video $\hat{V} = G(V, S, T, p)$.

The target tracks $T$ equal $S$ before the edit begins. 
Afterward, $T$ differs from $S$ only in the tracks that the prompt affects. Background tracks keep their source positions and may change only their visibility, so $T$ preserves the camera motion.
We add points that exist only in the edited video to both sets and mark them invalid in every source frame.

\subsection{Trajectory Agent}
\label{sec:agent}
Our trajectory agent is a coding agent~\cite{react,sweagent} that produces $S$ and $T$ for a
given $V$ and $p$.
Unlike a single VLM response, the agent runs a VLM in a loop of reasoning, tool calls, and observations, so it can measure with programs, build outputs as code, and check intermediate results.

\vspace{-2mm}
\paragraph{Task and tools.}
The agent works in a sandbox with a shell, file tools, and two vision tools. SAM~3.1~\cite{sam3} segments and tracks the objects named in a text query, and AllTracker~\cite{alltracker} estimates dense point trajectories from a query frame, with visibility and confidence.
The agent can also extract and view video frames.
Its input consists of the source video, the prompt, the track format, and a task description that states the
requirements on the tracks.
The source tracks must be measurements of $V$. They must cover every moving entity and the points that the edit acts on, with no limit on their number. The agent leaves a point that it cannot localize as invalid rather than interpolating it.
The target tracks must follow the definition in \cref{sec:prelim} and change only what the prompt requires. The edited motion must also be smooth and physically plausible, \eg, with
consistent limb lengths and contacts.
The agent then works autonomously in a single session: it extracts and views frames, runs the
tools, writes and executes scripts, draws the tracks over the frames, and fixes the problems it
finds.
Finally, the agent submits the tracks with a description of its procedure, and a checker verifies their format. If the tracks fail the check, we count the edit as a failure.

\vspace{-2mm}
\paragraph{Measuring the source tracks.}
The agent decides what to track and how.
Typically, it prompts SAM~3.1 with the entities of the scene (\eg, \emph{``man in white shirt''},
\emph{``red ball''}) to obtain a mask of each entity in every frame, and runs AllTracker from 1 to 25 query frames, often forward and backward, to obtain dense trajectories. From these masks and trajectories, the agent samples tracks: landmarks such as joints, hands and the head, points on the
surface inside each mask, and corners on the background outside all masks.
To decide visibility, the agent combines the tools. For example, a point is visible only if AllTracker marks it visible, the point lies inside the mask of its own entity and outside those of the others, and its
forward--backward tracking is consistent.
For objects whose mask is more informative than their texture, points come from the mask,
such as the center of a ball from a circle fitted to its contour.
Where the tools fail but a point is clearly visible, the agent places the point by hand on zoomed frames.

\vspace{-2mm}
\paragraph{Writing the target tracks.}
The agent writes code that turns the source tracks into target tracks.
To preserve the camera motion, the agent can first stabilize the tracks, \eg, with per-frame homographies fitted to the background tracks, author the edit in these stabilized coordinates, and map the result back. The edit itself comes from simple models, such as limbs posed by inverse kinematics with their
measured lengths, an object that moves with the hand until the hand releases it, projectile motion
under gravity, or, for the collisions of pool balls, a 2D simulation on the table plane that is
mapped into the image through a pinhole camera fitted to the scene.
For the frames before the edit and for the entities that the prompt does not affect, the code copies the source tracks.
Finally, the agent estimates which points are visible in the edited scene and checks the result by
drawing the tracks over the frames.

\vspace{-2mm}
\paragraph{Review \& revision.}
However, even plausible tracks can produce a video with errors or miss a sub-event that the prompt requires.
After generation (\cref{sec:generator}), the agent starts a fresh session to review the result.
This session receives the source video, the prompt, the tracks, and the generated video with the target tracks drawn on it, and can use the same tools, \eg, to track points in the generated video.
It judges whether the video carries out the prompt, is physically plausible, follows the target
tracks, and keeps the camera motion and the static scene.
Each listed problem comes with its frames and its likely cause: the tracks, the V2V model, or unclear. Before attributing a problem to the V2V model, the session checks whether the target tracks
themselves express the required motion.
The verdict is \emph{accept} if the video has no problems or if changing the tracks cannot fix them, and \emph{revise} otherwise.
For \emph{revise}, the user decides whether to continue. If so, the same session fixes the problems attributed to the tracks or of unclear cause. 
The checker then verifies the revised tracks, and the V2V model regenerates the video.
The loop can repeat until the reviewing session accepts the result.

\vspace{-2mm}
\paragraph{Extension: inverse graphics for complex physics.}
Collisions among many objects, such as a collapsing tower, are hard to write as 2D tracks.
For such edits, we optionally equip the agent with inverse graphics, inspired by 4DCodeBench~\cite{fourdcodebench}. 4DCodeBench reconstructs a video from a static camera as a 4D scene in Blender. In contrast, our reconstruction also recovers camera motion. 
Another agent session then changes only the physical causes, such as hand motion, and simulates the outcome with a physics engine. Instead of rendering the simulated scene, we project the same 3D points of the reconstructed and the simulated scenes into source and target tracks. Our V2V model therefore keeps the real appearance of the source video.

\subsection{Track-Conditioned V2V Model}
\label{sec:generator}
\begin{figure}[t]
  \centering
  \includegraphics[width=\linewidth]{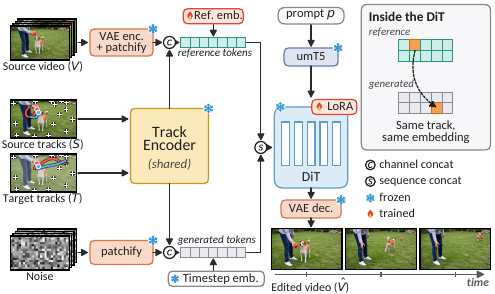}
  \caption{\textbf{Track-conditioned V2V model.}
  The source video $V$ and the noise become reference tokens (teal) and generated tokens (gray). Each track has one embedding (right, orange), placed at its source positions for the reference tokens and at its target positions for the generated tokens. A generated token therefore takes its appearance from the reference token of the same track through joint self-attention. We fine-tune the DiT with LoRA together with the reference embedding (Ref.\ emb.) and freeze all other modules.}
  \label{fig:arch}
\end{figure}
\paragraph{Architecture and training.}
Given the source and target tracks from the trajectory agent, our V2V model (\cref{fig:arch}) generates the edited video from $V$, $S$, $T$ and $p$.
The whole source video serves as the reference. We encode and patchify $V$ and the noise into reference and generated tokens and concatenate them along the sequence. The reference tokens use a learned reference embedding instead of the timestep embedding.
Each track gets one embedding from a single track encoder, taken from Go-with-the-Track~\cite{gwt}, an image-to-video (I2V) track-conditioned video model. 
The encoder places this embedding at the source positions of the track for the reference tokens and at its target positions for the generated tokens. We concatenate the track features with the tokens channel-wise.
Since the same embedding marks a point in both videos, the generated tokens can take appearance
from the corresponding points of the source video through joint self-attention.
The prompt enters through cross-attention, and the VAE decodes only the generated tokens into
$\hat{V}$.
We initialize the model from Go-with-the-Track. We then fine-tune the DiT with low-rank adaptation (LoRA)~\cite{lora}, together with the reference embedding, using the loss of \cref{eq:fm} on the generated tokens with $c = (p, V, S, T)$. We train first on synthetic and then on real-world pairs, and we use each pair in both directions.

\vspace{-2mm}
\paragraph{Training data collection.}
Training requires two videos of the same scene with corresponding tracks.
We render synthetic pairs with Kubric~\cite{kubric}. The two videos share the objects, the background and a moving camera, but the objects start from different positions and move along different random trajectories. The tracks are exact points on the object meshes.
For real-world motion, we split the first 98 frames of a WISA-80K~\cite{wisa} video into two
consecutive 49-frame clips that form a pair. We filter the videos so that the two clips are
consistent and their tracks are reliable.
To this end, we discard videos with a shot cut, with changing overlay text, or with a moving camera. To detect camera motion, we estimate the camera pose in every frame with ViPE~\cite{vipe} and require the rotation and translation to stay small over the 98 frames.
SAM~3.1 must segment the same object instances in both clips, and every instance must have reliable tracks in both clips, \ie, tracks that are valid in most frames of each clip.
Finally, at least one track must move by 2\% of the image diagonal within a clip and differ by
0.5\% between the two clips,
so that the pair contains a motion change.
To build the tracks, we prompt Qwen3.8-27B~\cite{qwen38} to list the objects and name their landmarks.
For a person, ViTPose++~\cite{vitpose} detects 13 body joints. For a simple object such as a ball, we use the center of its SAM~3.1 mask. For other objects, Qwen3.8-27B localizes each landmark in a crop of the object.
AllTracker then follows these points through both clips. Qwen3.8-27B also captions each clip.
Details are in the supplementary material.

%% file: sec/4_experiments.tex
\section{Experiments}
\label{sec:experiments}

We evaluate our method on motion edits against
open video editors and commercial video generation models.

\subsection{Experimental Setup}
\label{sec:exp_setup}

\paragraph{Evaluation set.}
We collect 20 videos from the web and from video generation
models~\cite{minimaxh3,seedance25,wan}, and write a prompt for each video that changes the \emph{motion} or the \emph{events} of the scene rather than its appearance.
The edits cover human and animal motion, sports, interactions between entities, and physical chain reactions, often with several entities and contacts.
We resize each video to 832$\times$480 and sample 49 frames, matching the input format of our
V2V model.

\vspace{-2mm}
\paragraph{Implementation details.}
Our trajectory agent is Claude Code with Claude Opus~5.5 at high reasoning effort, using
SAM~3.1~\cite{sam3} and AllTracker~\cite{alltracker} as tools.
After the first generation, a fresh session of the same agent reviews the edited video and
returns \emph{accept} or \emph{revise}. For \emph{revise}, we decide whether the agent revises the tracks. In our experiments, the agent revises 7 of the 20 edits, each once.
For the V2V model, we fine-tune Go-with-the-Track~\cite{gwt} with a rank-64 LoRA~\cite{lora}. This model builds on Wan2.2-A14B~\cite{wan}. Training has two stages: 1{,}400 steps on 3{,}000 synthetic pairs, then 1{,}300 steps on about 300 real-world pairs with the same LoRA. We use a learning rate of $10^{-4}$, 50 warm-up steps, and gradient accumulation of~2.
Training takes about 5.5 GPU-days on NVIDIA RTX PRO 6000 GPUs.
Details are in the supplementary material.

\subsection{Baselines and Evaluation Protocol}
\label{sec:exp_baselines}

\paragraph{Baselines.}
We compare with methods that edit a source video according to a text prompt alone.
VideoCoF~\cite{videocof} is an open video editor, and Aurora~\cite{aurora} is an open editor built on a tool-using agent. MiniMax-H3~\cite{minimaxh3} and Seedance~2.5~\cite{seedance25} are recent commercial video generation models that accept a reference video and a prompt. We run both commercial models through the OpenRouter API~\cite{openrouter}.
For a fair comparison, every method receives the same source video and prompt, and we resize all results to 832$\times$480.
Seedance~2.5 rejected or failed on 4 of the 20 source videos, \eg, when its privacy check flagged possible real people, so we average its scores over the remaining 16 edits.
Trajectory-based video motion editing methods are closer to our setting, but we cannot evaluate them. Edit-by-Track~\cite{editbytrack} and MotionV2V~\cite{motionv2v} have not released their code. ReVideo~\cite{revideo} takes a bounding box of the region to edit instead of a text prompt.

\vspace{-2mm}
\paragraph{VLM judge.}
Since no ground-truth edited video exists, we use Gemini~4 Argon~\cite{gemini} as a judge. This judge takes videos directly as input and comes from a different model family than our agent.
The judge reports two metrics.
\textbf{Edit accuracy} (Edit Acc.) measures how much of the prompt the edited video carries out.
Gemini~4 Argon splits each prompt into 2--6 events, and we verify these events by hand. All methods use the same events. The judge scores each event 1 if the video shows it as described, 0.5 if the video shows it only partly, and 0 if the video does not show it. Edit accuracy is the mean score in percent.
\textbf{Preservation} (Pres.) measures, on a 1--5 scale, how well the edited video keeps what
the prompt does not ask to change, such as the background, the camera motion, and the unmentioned entities.
To reduce the variance of a single response, the judge evaluates each edited video three
times at temperature 1.0, and we average both metrics over the three responses.
Details and judge prompts are in the supplementary material.

\vspace{-2mm}
\paragraph{User study.}
In a user study, we compare our method with Aurora and MiniMax-H3, the best open editor and the best commercial model by edit accuracy (\cref{tab:main}).
Each of 40 participants views 40 pairs (20 edits, two baselines). Each pair shows the source video, the prompt, and the results of our method and one baseline. We randomize the order of the pairs and the left--right placement of the results. Participants choose the better result, considering prompt following and preservation of the unedited parts.

\subsection{Comparison with Baselines}
\label{sec:exp_main}

\begin{table}[t]
  \centering
  \small
  \caption{\textbf{VLM evaluation on 20 motion edits.}
  Edit Acc.: edit accuracy in percent. Pres.: preservation (1--5).
  Seedance~2.5 rejected or failed on 4 source videos, so we average its scores over the other 16 edits (see the supplement for all methods on these 16). Single pass: w/o review \& revision. Go-with-the-Track receives the first frame and our final tracks, \ie, the same tracks as the last row. We mark the \best{best} and \second{second best}.}
  \label{tab:main}
  \vspace{-1mm}
  \setlength{\tabcolsep}{4pt}
  \begin{tabular}{lcc}
    \toprule
    Method & Edit Acc.$\uparrow$ & Pres.$\uparrow$ \\
    \midrule
    VideoCoF~\cite{videocof}                 & 4.6          & 3.73 \\
    Aurora~\cite{aurora}                     & 7.2          & 2.92 \\
    MiniMax-H3~\cite{minimaxh3}              & 81.3         & 3.25 \\
    Seedance~2.5~\cite{seedance25}          & 69.4         & 3.12 \\
    \midrule
    \ours (single pass)                      & 82.7         & \second{3.93} \\
    \midrule
    Go-with-the-Track~\cite{gwt} + our final tracks & \second{84.7} & 3.58 \\
    \textbf{\ours}                           & \best{87.7}  & \best{3.97} \\
    \bottomrule
  \end{tabular}
\end{table}

\begin{table}[t]
  \centering
  \small
  \caption{\textbf{User study.} Win rate of our method against each baseline, \ie, the percentage
  of votes preferring it (800 votes per baseline).}
  \label{tab:user_study}
  \vspace{-1mm}
  \setlength{\tabcolsep}{6pt}
  \begin{tabular}{lc}
    \toprule
    \ours vs. & Win rate (\%) \\
    \midrule
    Aurora~\cite{aurora}           & 97.6 \\
    MiniMax-H3~\cite{minimaxh3}    & 56.6 \\
    \bottomrule
  \end{tabular}
\end{table}

\begin{figure*}[t]
  \centering
  \setlength{\tabcolsep}{1pt}
  \renewcommand{\arraystretch}{0.5}
  \newlength{\qualw}\setlength{\qualw}{0.485\linewidth}
  \newlength{\qualh}\setlength{\qualh}{0.0695\linewidth}
\vspace{-1mm}
  \begin{tabular}{@{}c@{\hspace{2pt}}c@{\hspace{4pt}}c@{}}
    & \parbox{\qualw}{\centering\scriptsize\emph{``\ldots Number 88 catches the ball with both hands \ldots\ Number 9 does not get the ball \ldots\ The yellow-jersey defender \ldots\ blocks his path.''}}
    & \parbox{\qualw}{\centering\scriptsize\emph{``The soccer player kicks the ball toward the left side of the goal \ldots\ the goalkeeper \ldots\ runs to the left side of the goal \ldots\ catches it in both hands \ldots''}} \\[2pt]
    \rotatebox{90}{\makebox[\qualh][c]{\scriptsize Source}} &
    \includegraphics[width=\qualw]{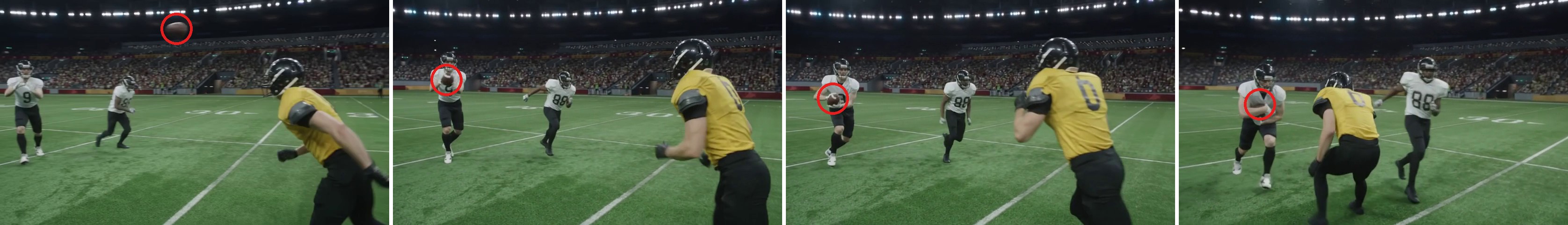} &
    \includegraphics[width=\qualw]{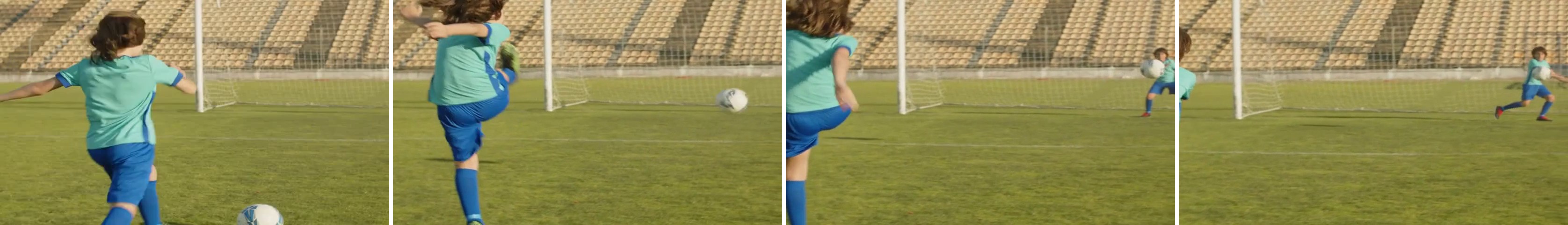} \\
    \rotatebox{90}{\makebox[\qualh][c]{\scriptsize VideoCoF}} &
    \includegraphics[width=\qualw]{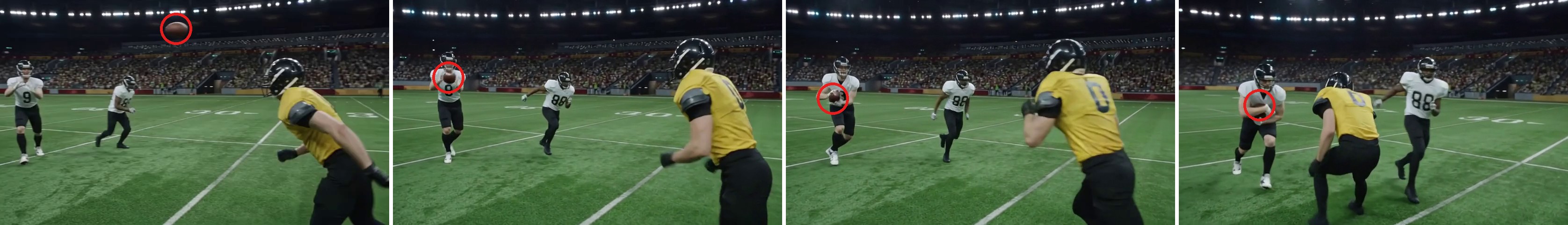} &
    \includegraphics[width=\qualw]{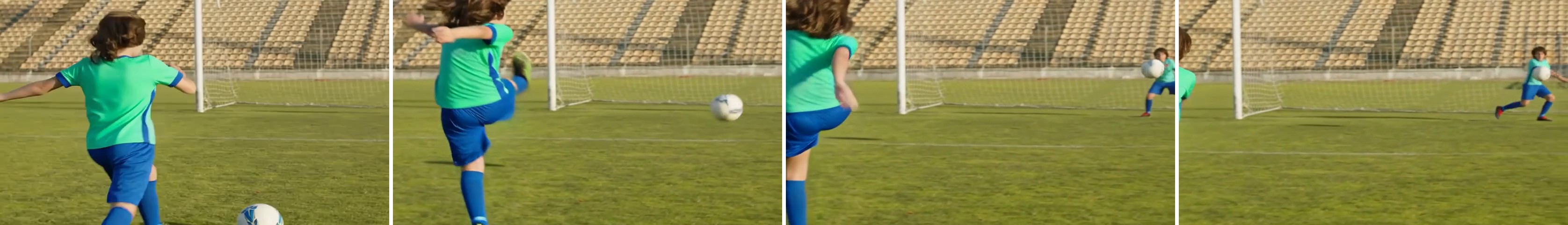} \\
    \rotatebox{90}{\makebox[\qualh][c]{\scriptsize Aurora}} &
    \includegraphics[width=\qualw]{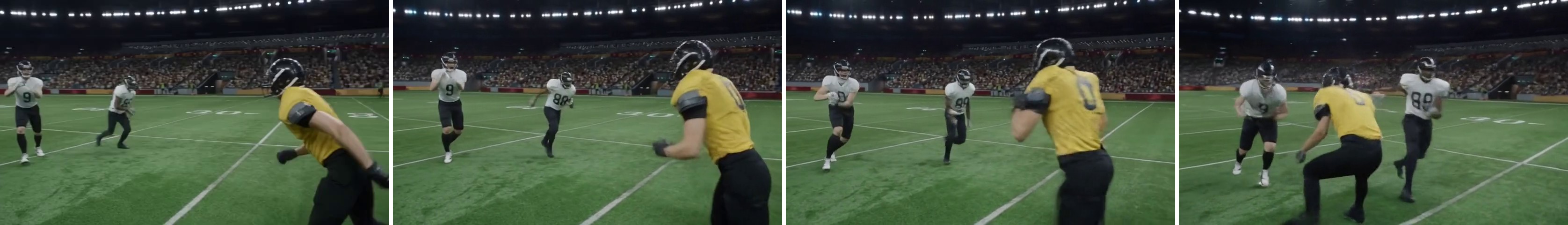} &
    \includegraphics[width=\qualw]{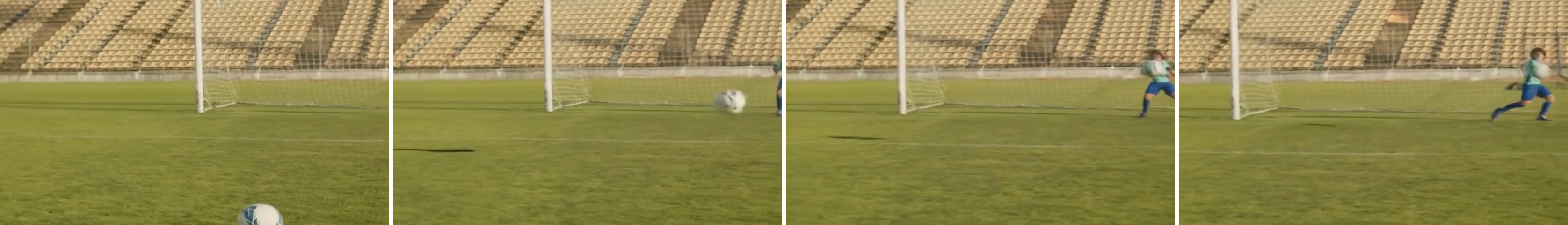} \\
    \rotatebox{90}{\makebox[\qualh][c]{\scriptsize\shortstack{MiniMax-\\H3}}} &
    \includegraphics[width=\qualw]{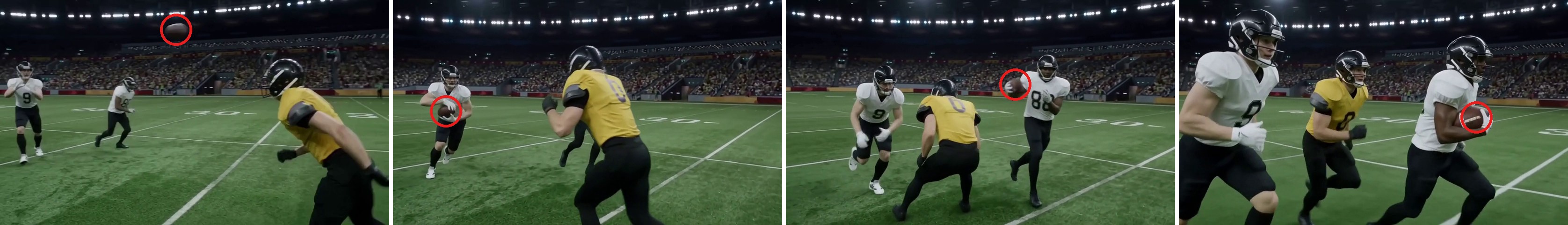} &
    \includegraphics[width=\qualw]{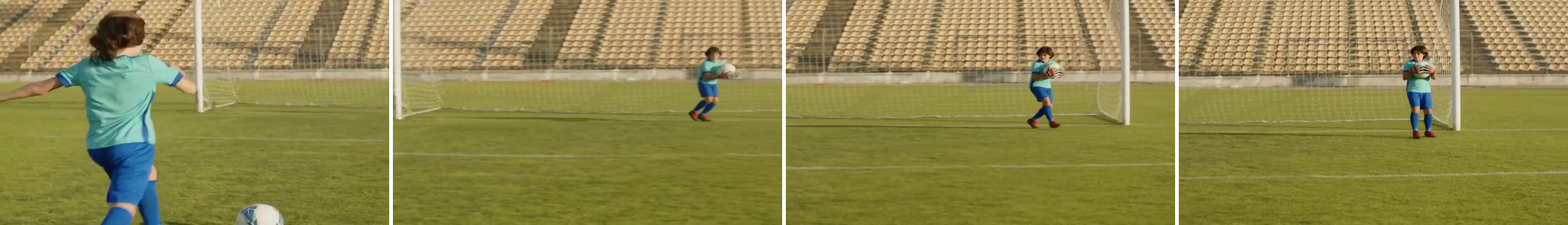} \\
    \rotatebox{90}{\makebox[\qualh][c]{\scriptsize\shortstack{Seedance\\2.5}}} &
    \includegraphics[width=\qualw]{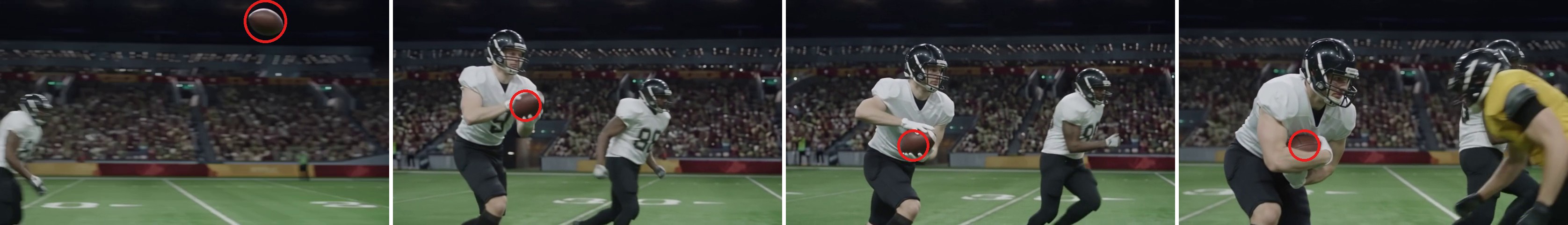} &
    \includegraphics[width=\qualw]{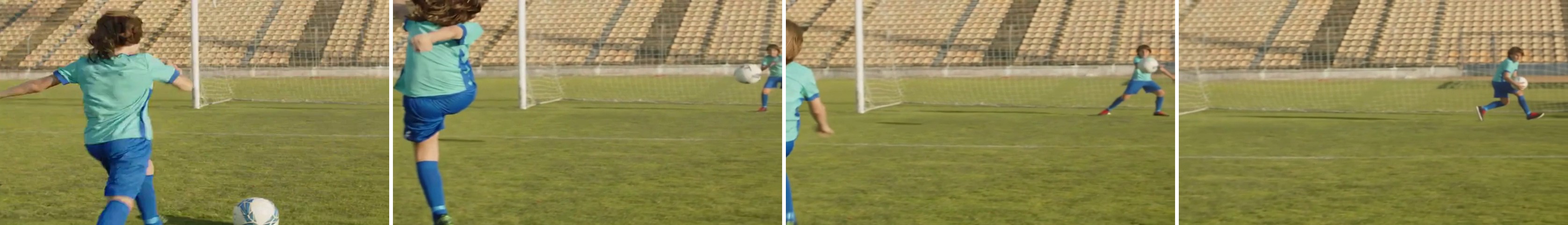} \\
    \rotatebox{90}{\makebox[\qualh][c]{\scriptsize\shortstack{Go-with-\\the-Track}}} &
    \includegraphics[width=\qualw]{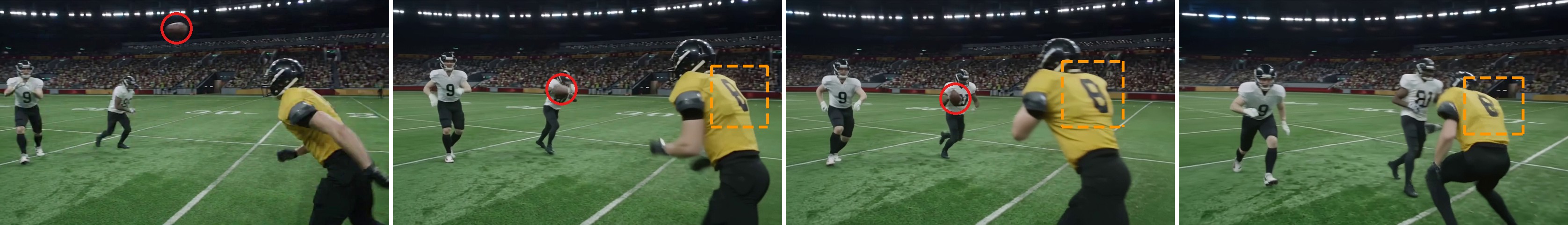} &
    \includegraphics[width=\qualw]{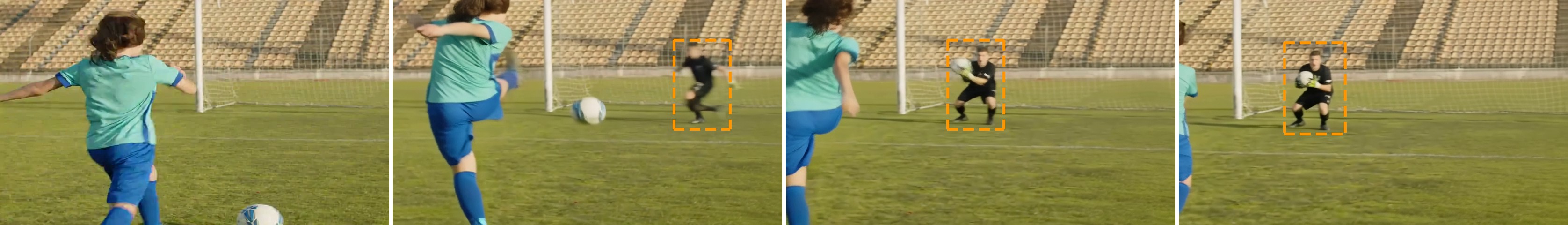} \\
    \rotatebox{90}{\makebox[\qualh][c]{\scriptsize \textbf{\ours}}} &
    \includegraphics[width=\qualw]{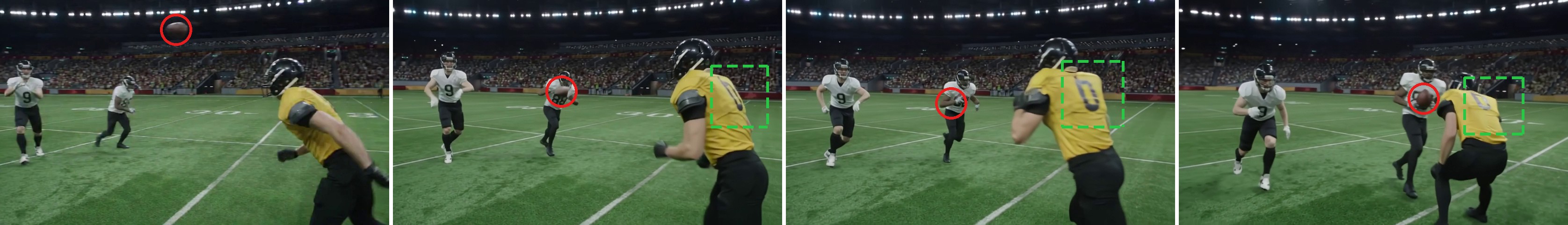} &
    \includegraphics[width=\qualw]{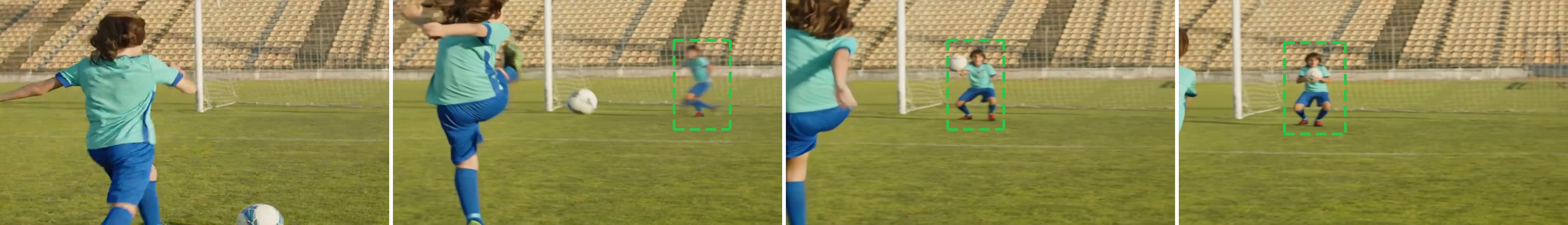} \\
    & \includegraphics[width=\qualw]{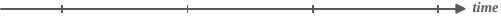}
    & \includegraphics[width=\qualw]{figs/qual/time_axis.pdf} \\
  \end{tabular}
  \vspace{-1mm}
  \caption{\textbf{Qualitative comparison.}
  Each row shows four frames of a result. We abbreviate the prompts.
  \emph{Left:} the ball must go to number 88 instead of number 9. Red circles mark the ball.
  VideoCoF and Seedance~2.5 keep the source pass to number 9, and Aurora removes the ball. In MiniMax-H3, number 9 catches the ball, then it jumps to number 88. Our method makes number 88 catch the ball, and the defender turns to block him.
  \emph{Right:} the ball must go to the left side of the goal, where the goalkeeper catches it.
  VideoCoF, MiniMax-H3 and Seedance~2.5 keep the source kick to the right, and Aurora removes the kicker. In our result, the ball goes to the left and the goalkeeper runs over to catch
  it.
  Go-with-the-Track sees only the first frame and invents what it does not show (orange): the defender's 0 becomes 8, and the late goalkeeper wears black. Ours keeps both (green).}
  \label{fig:qualitative}
\end{figure*}

\paragraph{Results.}
Our method achieves the best edit accuracy and preservation (\cref{tab:main}), and participants of
the user study prefer it over Aurora in 97.6\% and over MiniMax-H3 in 56.6\% of votes (\cref{tab:user_study}).
Among the baselines, VideoCoF and Aurora target appearance edits, such as adding or replacing objects,
so they almost never change the motion.
MiniMax-H3 and Seedance~2.5 follow the prompt far more often than VideoCoF and Aurora (81.3 and 69.4 vs.\ 4.6 and 7.2 Edit Acc.). However, they regenerate the whole scene, so their preservation is below that of VideoCoF and ours.
The two edits in \cref{fig:qualitative} contradict the source motion. On these edits, MiniMax-H3 and Seedance~2.5 fall back to the source motion or take implausible shortcuts. In the soccer edit, both keep the source kick to the right.
In contrast, our method performs both edits while preserving the background and camera motion.
Even without review \& revision, our method keeps the best preservation (3.93). Go-with-the-Track follows our final tracks (84.7) but, seeing only the first frame, invents unseen content (\cref{fig:qualitative}).

\subsection{Ablation Studies}
\label{sec:exp_ablation}

\begin{table}[t]
  \centering
  \small
  \caption{\textbf{Ablation on producing the target tracks.}
  All rows use our V2V model and the same VLM (Claude Opus~5.5). Without the coding agent, the
  VLM outputs the target coordinates directly. Rows 1--3 are the VLM-direct, w/o tools and w/o review \& revision variants. All rows share the source tracks of the full method.}
  \label{tab:ablation_tracks}
  \vspace{-1mm}
  \setlength{\tabcolsep}{3.5pt}
  \begin{tabular}{@{}cccc|cc@{}}
    \toprule
    \multirow{2}{*}{VLM} & Coding & \multirow{2}{*}{Tools} & Review \& & Edit & \multirow{2}{*}{Pres.$\uparrow$} \\
    & agent & & revision & Acc.$\uparrow$ & \\
    \midrule
    \checkmark &            &            &            & 72.3 & 3.73 \\
    \checkmark & \checkmark &            &            & 82.0 & 3.80 \\
    \checkmark & \checkmark & \checkmark &            & 82.7 & 3.93 \\
    \checkmark & \checkmark & \checkmark & \checkmark & \textbf{87.7} & \textbf{3.97} \\
    \bottomrule
  \end{tabular}
\end{table}

\begin{table}[t]
  \centering
  \small
  \caption{\textbf{Ablation on the training data of the V2V model.}
  Both rows receive the same target tracks.}
  \label{tab:ablation_data}
  \vspace{-1mm}
  \setlength{\tabcolsep}{5pt}
  \begin{tabular}{cc|cc}
    \toprule
    Synthetic data & Real-world data & Edit Acc.$\uparrow$ & Pres.$\uparrow$ \\
    \midrule
    \checkmark &            & 83.7 & 3.95 \\
    \checkmark & \checkmark & \textbf{87.7} & \textbf{3.97} \\
    \bottomrule
  \end{tabular}
\end{table}

\begin{table}[t]
  \centering
  \small
  \caption{\textbf{Different agents and models.}
  All rows use the same task, tools, and V2V model, without review \& revision (single pass).}
  \label{tab:ablation_agent}
  \vspace{-1mm}
  \setlength{\tabcolsep}{6pt}
  \begin{tabular}{llcc}
    \toprule
    Agent & Model & Edit Acc.$\uparrow$ & Pres.$\uparrow$ \\
    \midrule
    Codex       & GPT-6 Astra             & 83.8 & 3.93 \\
    Claude Code & Claude Fable~5.2        & 82.6 & 3.92 \\
    Claude Code & Claude Opus~5.5           & 82.7 & 3.93 \\
    \bottomrule
  \end{tabular}
\end{table}

\begin{table}[t]
  \centering
  \small
  \caption{\textbf{Reasoning effort of the agent.}
  Claude Opus~5.5 at each reasoning effort, with the same tools and V2V model and without
  review \& revision, to evaluate single-pass track generation. The last row is our full method (high effort with review \& revision). Tokens: mean number of agent tokens per edit (input, cache reads and writes, and output).}
  \label{tab:ablation_effort}
  \vspace{-1mm}
  \setlength{\tabcolsep}{6pt}
  \begin{tabular}{lccc}
    \toprule
    Effort & Edit Acc.$\uparrow$ & Pres.$\uparrow$ & Tokens \\
    \midrule
    Low                & 60.1 & 3.80 & 0.27M \\
    Medium             & 74.1 & 3.92 & 1.57M \\
    High               & 82.7 & 3.93 & 4.49M \\
    XHigh              & 84.6 & 3.92 & 16.31M \\
    Max                & 87.3 & 3.87 & 37.37M \\
    \midrule
    High + review \& revision & 87.7 & 3.97 & 5.43M \\
    \bottomrule
  \end{tabular}
\end{table}

\begin{figure}[t]
  \centering
  \setlength{\tabcolsep}{1pt}
  \renewcommand{\arraystretch}{0.5}
  \newlength{\ablw}\setlength{\ablw}{0.315\linewidth}
  \newlength{\ablh}\setlength{\ablh}{0.1817\linewidth}
  \begin{tabular}{@{}c@{\hspace{2pt}}ccc@{}}
    & \scriptsize (a) VLM-direct & \scriptsize (b) w/o tools & \scriptsize (c) w/o review \& revision \\[2pt]
    \rotatebox{90}{\makebox[\ablh][c]{\scriptsize Variant}} &
    \includegraphics[width=\ablw]{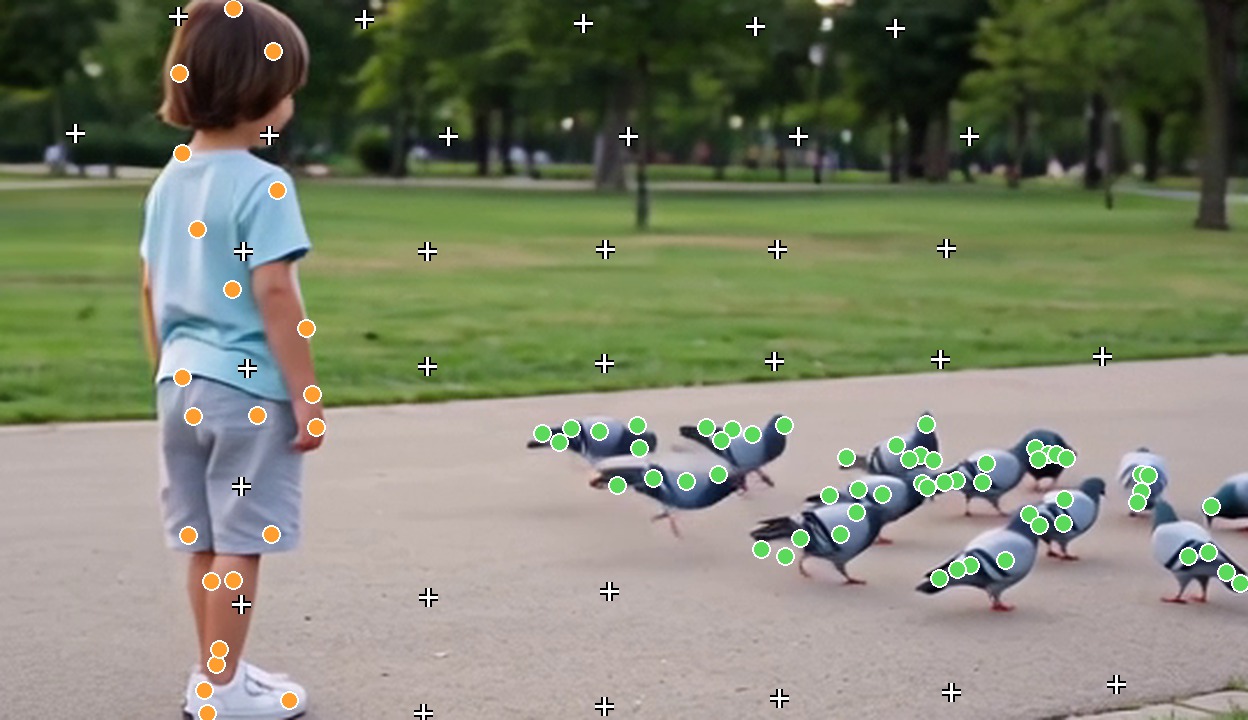} &
    \includegraphics[width=\ablw]{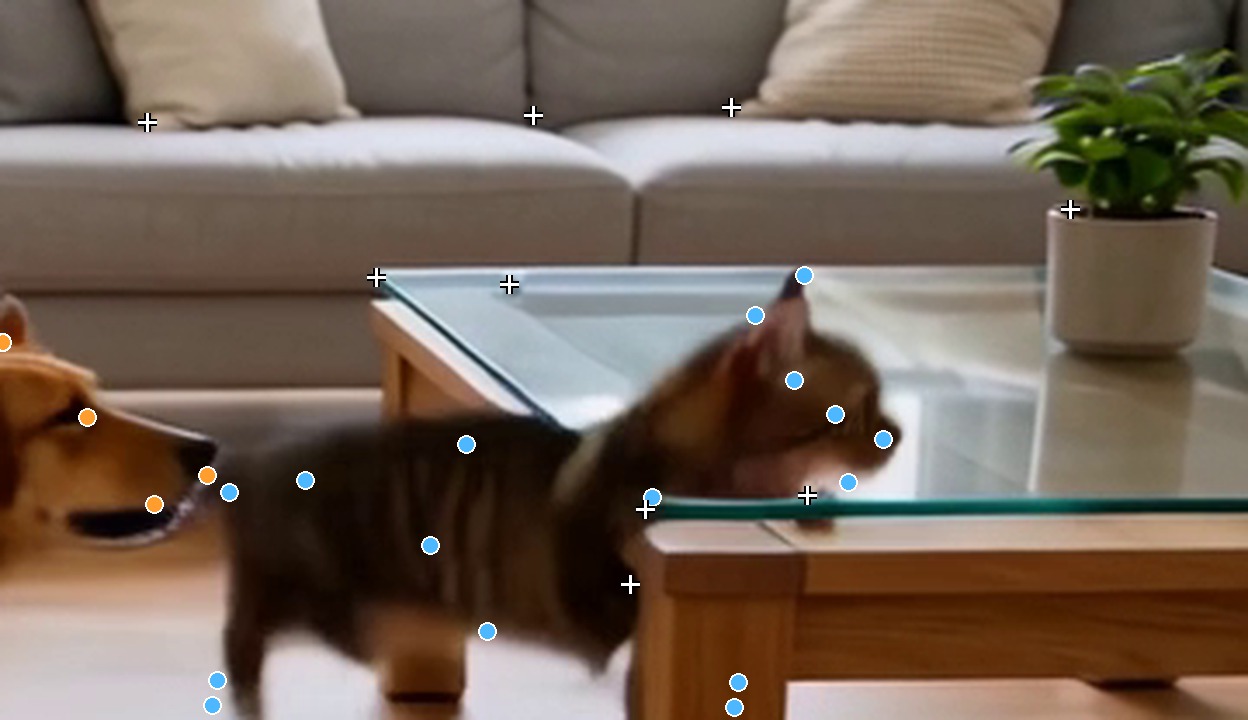} &
    \includegraphics[width=\ablw]{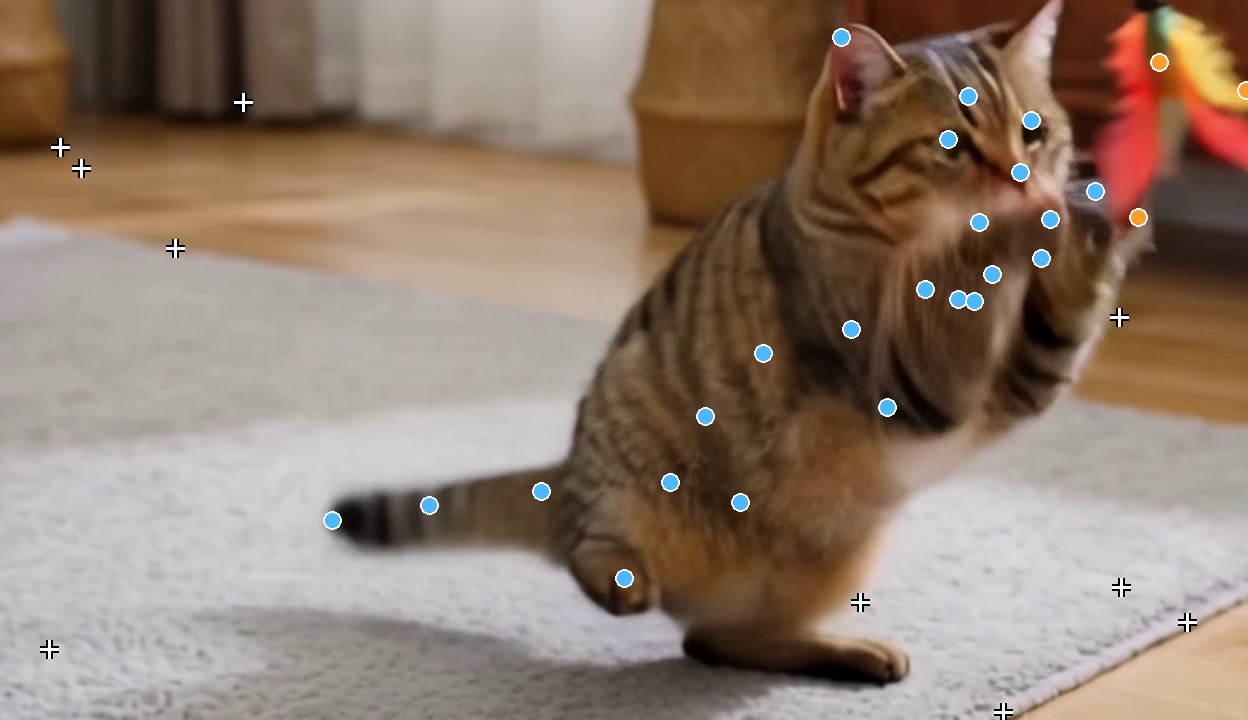} \\
    \rotatebox{90}{\makebox[\ablh][c]{\scriptsize \textbf{\ours}}} &
    \includegraphics[width=\ablw]{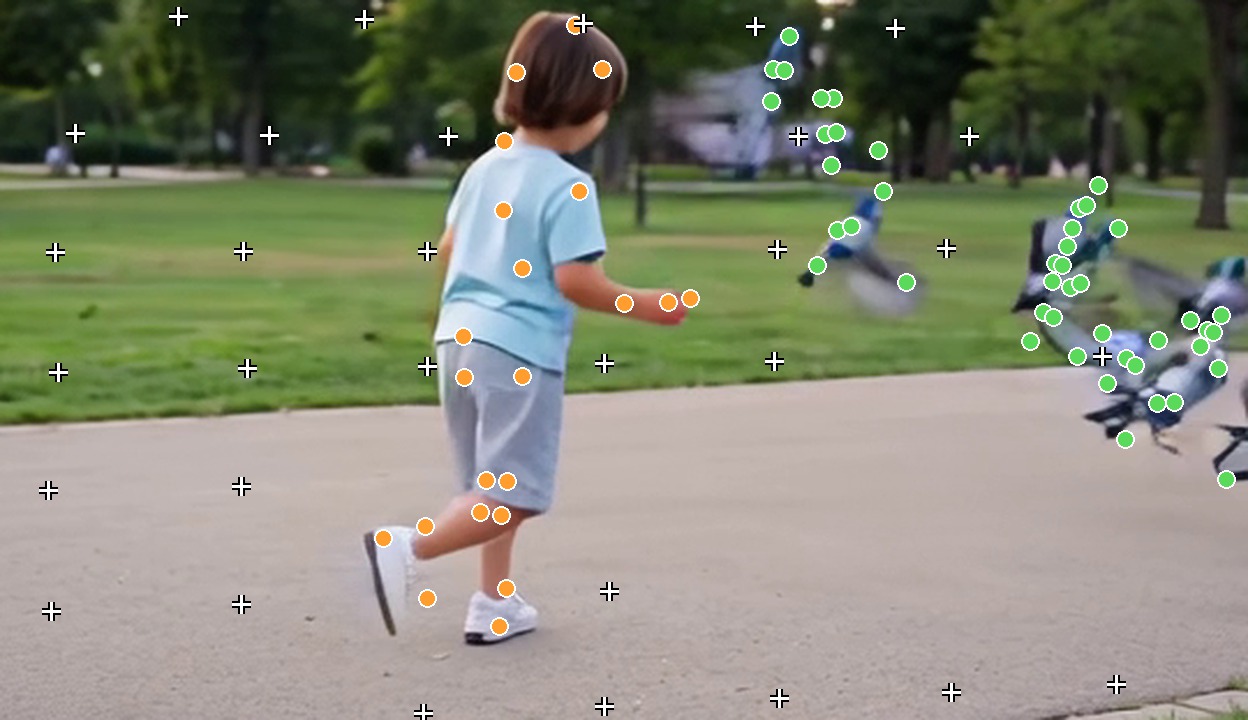} &
    \includegraphics[width=\ablw]{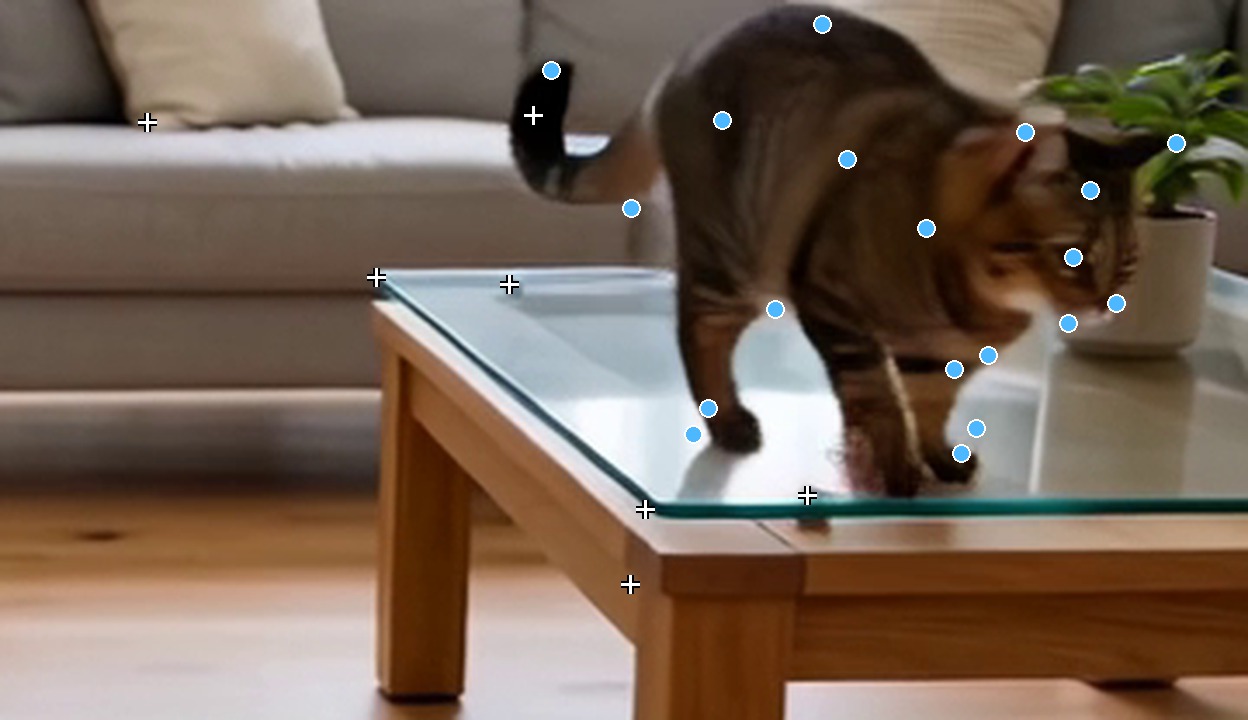} &
    \includegraphics[width=\ablw]{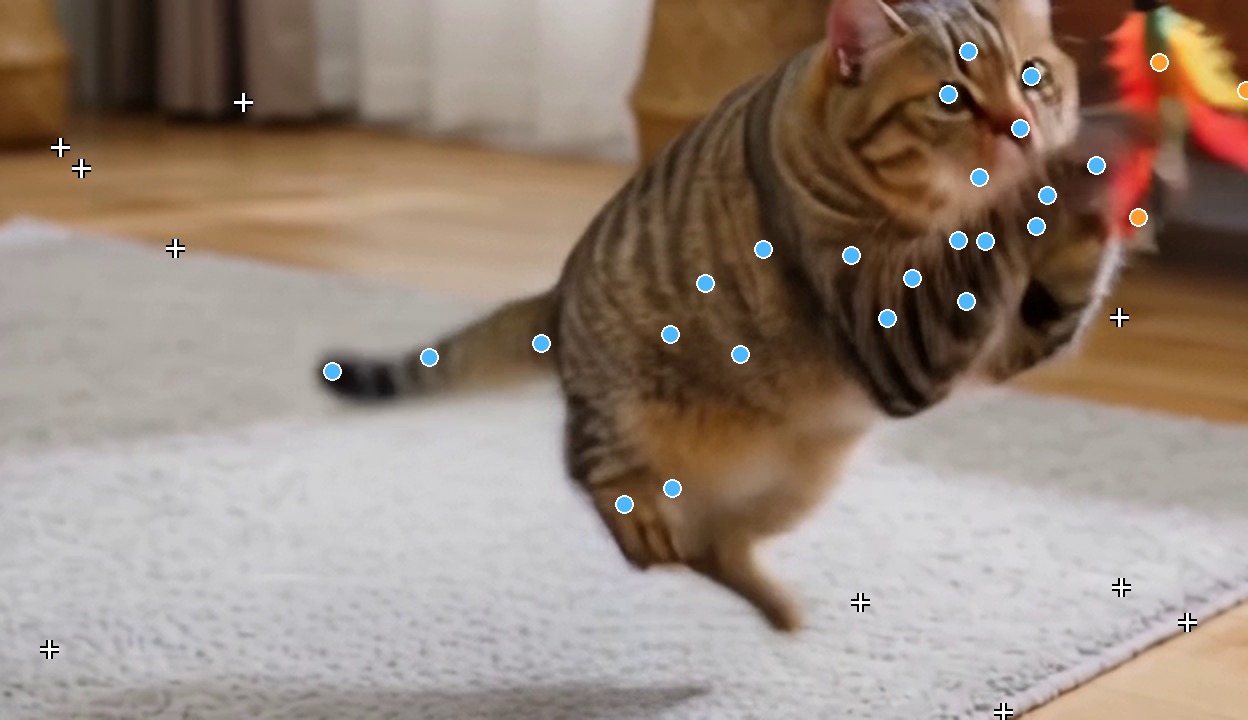} \\
  \end{tabular}
  \vspace{-1mm}
  \caption{\textbf{Effect of how we produce the target tracks.}
  Each column compares one variant of \cref{tab:ablation_tracks} with our full method on a crop of the same
  generated frame, overlaid with the target positions of the visible tracks
  (dots: foreground, $+$: background).
  The errors come from the tracks:
  (a)~The VLM-direct tracks move the child without steps, so the child glides instead of running. (b)~Without tools, the tracks of the cat straddle the table edge, so the cat merges into the glass. (c)~Before the review, the tracks barely lift the body of the cat, so its hind paws stay on the floor.}
  \label{fig:ablation_qual}
\end{figure}

\paragraph{Producing target tracks.}
In \cref{tab:ablation_tracks}, the variants differ only in how they produce the target tracks.
In the \emph{VLM-direct} variant (first row), the VLM sees all 49 frames and the source tracks and writes
the target coordinates directly in a single response, without tools or code.
The \emph{w/o tools} variant (second row) removes SAM~3.1 and AllTracker, so the agent must work out new positions, such as contacts, without them.
The \emph{w/o review \& revision} variant (third row) uses the tracks from before the review.
\cref{fig:ablation_qual} shows typical failures: VLM-direct tracks describe the motion too coarsely
(a), and without tools the agent places contacts imprecisely (b). Review \& revision mostly adds missed sub-events (c).

\vspace{-2mm}
\paragraph{Training data.}
Adding real-world data improves edit accuracy from 83.7 to 87.7 (\cref{tab:ablation_data}).
The synthetic scenes contain only rigid objects, whereas the real-world pairs add real people, animals and scenes.

\vspace{-2mm}
\paragraph{Agent and model.}
In \cref{tab:ablation_agent}, we run the same task in Codex with GPT-6 Astra and in Claude Code with
Claude Fable~5.2 and Claude Opus~5.5, each in a single pass without review \& revision.
All three perform similarly (82.6--83.8 Edit Acc.), suggesting that the pipeline transfers across agents and models.

\vspace{-2mm}
\paragraph{Reasoning effort.}
Edit accuracy grows with the reasoning effort of Claude Opus~5.5 (\cref{tab:ablation_effort}).
Beyond high effort, accuracy still improves, but at 3.6--8.3$\times$ the tokens.
We therefore use high effort to balance accuracy against token cost.
Adding review \& revision to high effort (last row) costs far fewer tokens than max effort (5.43M vs.\ 37.37M) and reaches a higher edit accuracy (87.7 vs.\ 87.3).

\subsection{Complex Physical Interactions}
\label{sec:exp_physics}

\begin{figure}[t]
  \centering
  \setlength{\tabcolsep}{1pt}
  \renewcommand{\arraystretch}{0.5}
  \newlength{\physw}\setlength{\physw}{0.93\linewidth}
  \newlength{\physh}\setlength{\physh}{0.1332\linewidth}
  \begin{tabular}{@{}c@{\hspace{2pt}}c@{}}
    \rotatebox{90}{\makebox[\physh][c]{\scriptsize Source}} &
    \includegraphics[width=\physw]{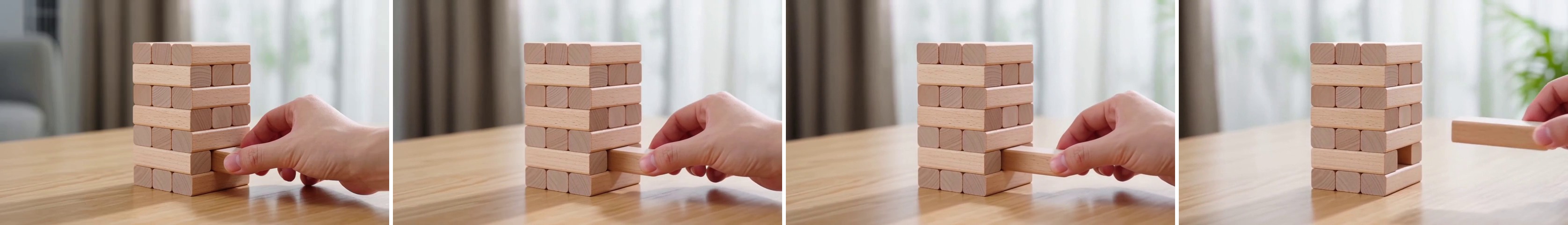} \\
    \rotatebox{90}{\makebox[\physh][c]{\scriptsize 2D tracks}} &
    \includegraphics[width=\physw]{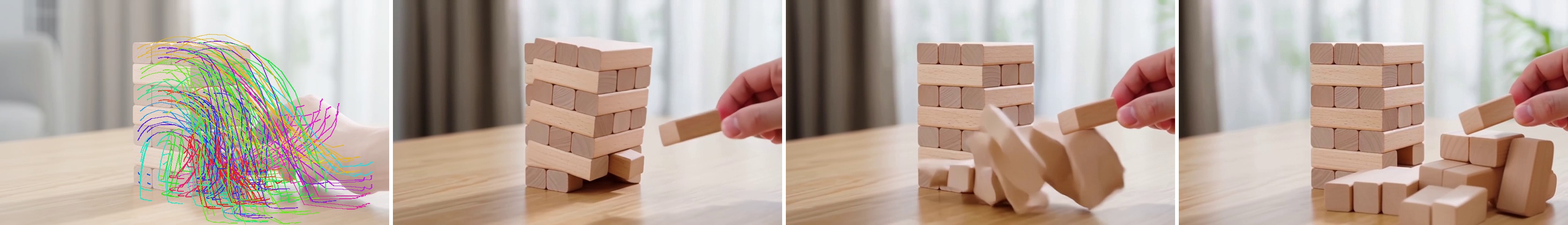} \\
    \rotatebox{90}{\makebox[\physh][c]{\scriptsize Simulation}} &
    \includegraphics[width=\physw]{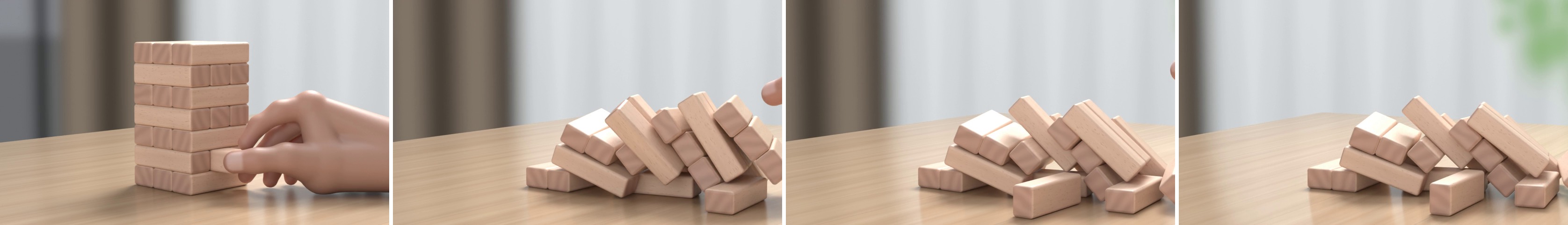} \\
    \rotatebox{90}{\makebox[\physh][c]{\scriptsize \textbf{Inv.\ graph.}}} &
    \includegraphics[width=\physw]{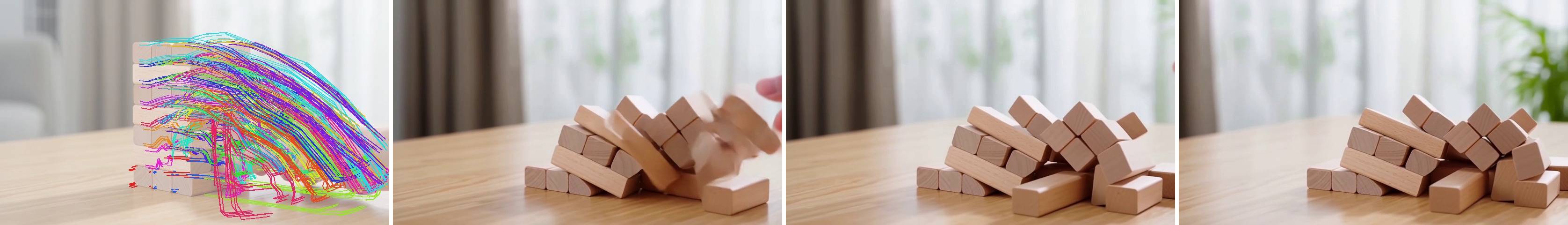} \\
    & \includegraphics[width=\physw]{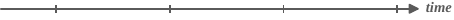} \\
  \end{tabular}
  \vspace{-1mm}
  \caption{\textbf{A complex physical interaction.}
  \emph{``\ldots\ the entire remaining tower tips and collapses under gravity.''}
  First column of rows 2 and 4: target tracks of all blocks.
  Written directly in 2D, the tracks tangle and confuse the V2V model, so the tower
  keeps standing.
  With inverse graphics, the simulation collapses correctly, but its Blender rendering does not look real. Its tracks instead drive our V2V model, and the result is a realistic collapse. This example and extension are not in our quantitative evaluation.}
  \label{fig:physics}
\end{figure}

For the collapsing tower in \cref{fig:physics}, the 2D tracks that the agent writes directly
tangle, and the tower keeps standing.
In contrast, with inverse graphics (\cref{sec:agent}), the tracks come from a physics simulation,
and our V2V model shows the collapse with the real appearance of the source video.
Both variants use Claude Fable~5.2.

%% file: sec/5_conclusion.tex
\section{Conclusion}
\label{sec:conclusion}
We present an agentic framework for text-driven video motion editing: a coding agent turns the prompt into explicit point tracks, and a track-conditioned V2V model carries them out. On edits of actions, interactions, and physical events, a VLM judge rates our method highest in edit accuracy and preservation among the compared methods. Ablations show that the coding agent, its tools, and review \& revision each contribute.
As coding agents and video models improve, we expect this division of labor between motion
reasoning and generation to become more effective.

\vspace{-2mm}
\paragraph{Limitations.}
Unlike instruction-based video editors, our method cannot add content that is absent from the source video, such as a new object. In addition, small, fast-moving objects can become blurry (see the supplement).

%% file: sec/X_suppl.tex
\clearpage
\maketitlesupplementary

Please visit our project page: \url{https://agentic-video-motion-editing.github.io/}, to view our video results: 30 further edits with an updated agent setup, two of them with a context video (\cref{sec:supp_more,sec:supp_context}); all 20 edits of our evaluation set with the target tracks written by our agent and side-by-side comparisons with all baselines; examples of the user hints and of the ablations with their tracks; and the inverse-graphics example with two agent models.


{\def\numberline#1{#1\hskip 1em}
 \setcounter{tocdepth}{1}\tableofcontents}

\section{Further Edits on the Webpage}
\label{sec:supp_more}
Our webpage shows 30 further edits, each with the source video, the prompt and our result; some of them use source videos of our evaluation set.
They use an updated agent setup: GPT-6.2 Astra in Codex at \emph{ultra} reasoning effort (Claude Fable~5.2 in Claude Code at \emph{max} effort for one edit), a task description that puts more emphasis on physically plausible motion, and ViPE~\cite{vipe} and Depth Pro~2~\cite{depthpro2} as additional tools for camera poses and metric depth.
The V2V model is the one of \cref{sec:supp_impl}.
These edits are not part of our quantitative evaluation.

\section{Context Video}
\label{sec:supp_context}
Some motions are hard to describe precisely in words, such as a dance style or the way two kangaroos fight.
The user can then also give a context video that shows such motion in another scene.
The agent receives it together with the prompt; the prompt still defines the edit, and where the two disagree, the agent follows the prompt.
Two of the 30 edits of \cref{sec:supp_more} use a context video, and our webpage shows each of them with and without it, with the same source video, prompt and agent.
Without the context video, the agent has to infer such motion from the prompt alone; with it, the agent can follow the motion shown in the context video.

\section{User Hints}
\label{sec:supp_hints}
Besides the prompt, the user can sketch part of the target motion: for one or more points, where the point should be at a few frames.
The agent receives these hints as pixel positions with frame indices, together with an image that draws them over the first frame.
A hint does not name the point it belongs to, so the agent infers it from the positions and the prompt.
For each hint, the target tracks must contain one track that lies within 3\,px of every hint position; between and around the hint frames, the agent writes the motion itself, smoothly and consistently for the rest of the entity and for every entity the edit affects.
A checker rejects target tracks that miss a hint.

\begin{figure*}[t]
  \centering
  \setlength{\tabcolsep}{1pt}
  \renewcommand{\arraystretch}{0.5}
  \newlength{\hintw}\setlength{\hintw}{0.96\textwidth}
  \begin{tabular}{@{}c@{}}
    \makebox[0.3333\hintw][c]{\scriptsize Source}\makebox[0.3333\hintw][c]{\scriptsize Ours, prompt only}\makebox[0.3333\hintw][c]{\scriptsize Ours, prompt + hints (rings: user hints)} \\[2pt]
    \includegraphics[width=\hintw]{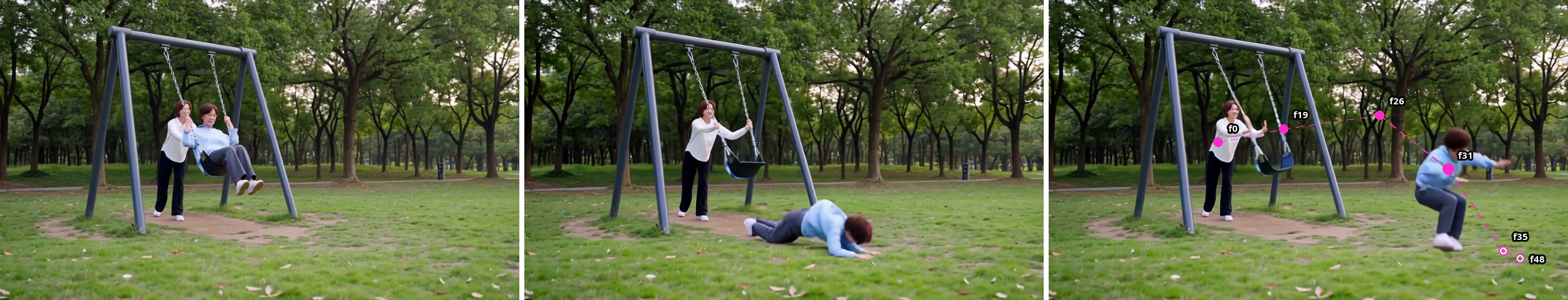} \\[2pt]
    \includegraphics[width=\hintw]{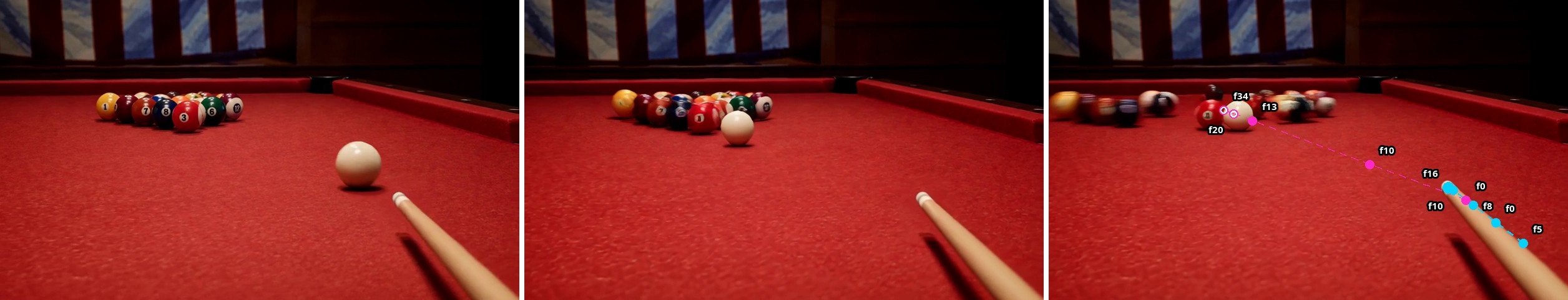} \\[2pt]
    \includegraphics[width=\hintw]{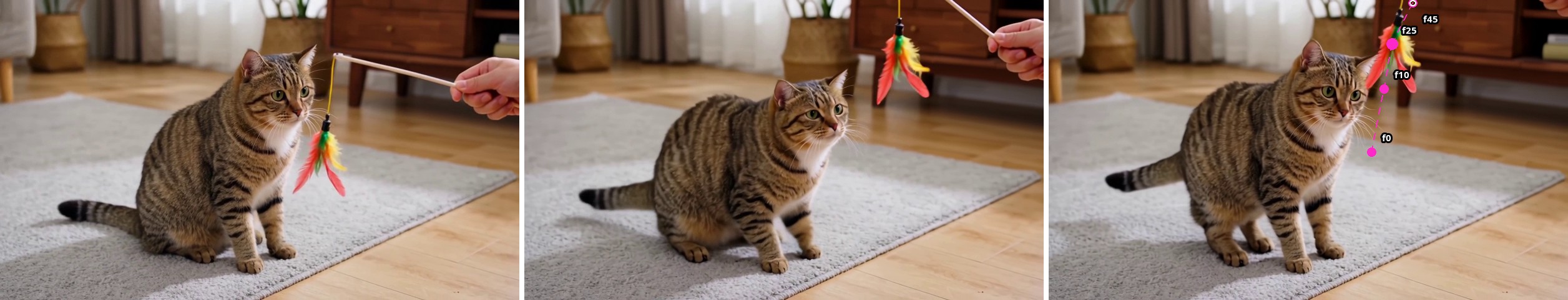} \\
  \end{tabular}
  \caption{\textbf{User hints.} Rings mark the hint positions, one color per hint, labelled with their frames and filled from their frame on; each row shows one frame (frames 31, 16 and 25). Row 1: the rider flies farther from the swing. Row 2: two hints, on the cue tip (cyan) and on the cue ball (pink), set when the cue strikes and when the cue ball reaches the rack, so the rack has already broken. Row 3: the feather follows the hinted path upward.}
  \label{fig:supp_hints}
\end{figure*}

\cref{fig:supp_hints} shows three examples, each from a single run without review \& revision.
With the prompt alone, the agent chooses where and when the motion goes; the hints let the user set it, \eg, how far the rider flies off the swing, when the cue ball reaches the rack, or how the feather is raised.
These results are not part of our quantitative evaluation.

\section{Implementation Details}
\label{sec:supp_impl}

\paragraph{Trajectory agent.}
The agent is Claude Code with Claude Opus~5.5 at \emph{high} reasoning effort.
It runs headless in a Landlock sandbox with six tools (shell, file read, write and edit,
glob and grep) and without web access. It has read-only access to SAM~3.1~\cite{sam3} and AllTracker~\cite{alltracker} and a limit of 6\,h per run.
After the first generation, a fresh session of the same agent configuration reviews the edited
video, reports the problems it finds, and returns \emph{accept} or \emph{revise}.
For \emph{revise}, we decide whether the same session revises the tracks. In our experiments, the agent revises 7 of the 20 edits, each once.
\cref{sec:supp_prompts} gives the full task, review and fix instructions.

\paragraph{V2V model training.}
We fine-tune Go-with-the-Track~\cite{gwt}, an image-to-video (I2V) track-conditioned video model built on Wan2.2-A14B~\cite{wan}. We train a LoRA~\cite{lora} of rank~64 on the self-attention and feed-forward
layers of the DiT, together with the reference embedding. Its track encoder stays frozen.
Each track has a single embedding. We place it at its source positions in the reference and at its target positions in the generated video. This shared embedding ties each target point to its source point. Go-with-the-Track~\cite{gwt} computes this embedding from the target trajectory. We instead compute it from the source trajectory, because the reference video shows the source.
A point that exists only in the edited video, \ie, that is not visible in any source frame, has no source trajectory. For such a point, we compute the embedding from its target trajectory instead.
The reference input is the whole source clip rather than a single image.
We train the two experts of Wan2.2 (high and low noise) separately, each with timesteps
sampled from its own range.
Training proceeds in two stages that share the same LoRA.
\begin{itemize}
  \item \textbf{Synthetic stage.}
  We render 3{,}000 Kubric~\cite{kubric} scene pairs at 832$\times$480, 49 frames and 16\,fps.
  Each scene contains 4--12 objects from Google Scanned Objects~\cite{gso} and a moving camera (orbit, zoom,
  dolly or truck).
  The two videos of a pair share the objects, the background and the camera path, but the
  objects start from different positions and receive independent random velocities, simulated
  with PyBullet~\cite{pybullet}.
  Each object carries 3 tracks, fixed points on its mesh. We project them with the ground-truth poses and camera, so a clip has 12--36 tracks. A point is visible where it is the first surface hit inside the object's mask. We use each pair in both directions (6{,}000 training samples).
  We train for 1{,}400 steps.
  \item \textbf{Real-world stage.}
  Starting from the synthetic LoRA, we continue training on about 300 real-world pairs from
  WISA-80K~\cite{wisa}, one pair per video.
  Each pair consists of the first 98 frames of a video, split into two consecutive 49-frame
  clips used as source and target in both directions.
  We keep a video only if it passes all of the following checks.
  \begin{itemize}
    \item No shot cut.
    \item No changing overlay text (OCR and a VLM check).
    \item A nearly static camera, estimated with ViPE~\cite{vipe} (rotation at most $3^\circ$ and translation at most 5\,cm over the 98 frames).
    \item The same object instances segmented by SAM~3.1 in both clips.
    \item Reliable tracks for every non-background instance in both clips (valid in at least 40 of 49 frames).
    \item At least one track that moves within a clip and differs between the two clips.
  \end{itemize}
  Tracks are sparse: 13 body joints from ViTPose++~\cite{vitpose} for people, the center of the SAM~3.1 mask for
  simple objects, and landmarks localized by Qwen3.8-27B~\cite{qwen38} for other objects, tracked with AllTracker
  (1--53 tracks per clip, median 5).
  Qwen3.8-27B (FP8) captions each clip separately, and training uses the caption of the
  target clip.
  We train for 1{,}300 steps.
\end{itemize}
Both stages use a learning rate of $10^{-4}$ with 50 warm-up steps, gradient accumulation of 2,
and flow-matching timestep shift~5~\cite{sd3}. We train each expert on one NVIDIA RTX PRO 6000 GPU.
The synthetic and real-world stages take about 60 and 73 GPU-hours, respectively,
\ie, about 133 GPU-hours (5.5 GPU-days) in total.
At inference, we sample 49 frames at 832$\times$480 with 50 steps, classifier-free guidance~\cite{cfg} of~3
and seed~0.

\paragraph{Run time.}
On the 20 edits, the trajectory agent takes 21\,min on average (12--29\,min) to write the first tracks.
A review takes about 2\,min and a fix about 7\,min.
Our V2V model generates a video with 50 sampling steps in about 13\,min on one NVIDIA RTX PRO 6000 GPU.

\section{Example of a Trajectory-Agent Run}
\label{sec:supp_agent_example}
\begin{figure*}[t]
  \centering
  \setlength{\tabcolsep}{1pt}
  \renewcommand{\arraystretch}{0.5}
  \newlength{\agw}\setlength{\agw}{0.97\textwidth}
  \newlength{\agh}\setlength{\agh}{0.1389\textwidth}
  \begin{tabular}{@{}c@{\hspace{2pt}}c@{}}
    \rotatebox{90}{\makebox[\agh][c]{\scriptsize Source tracks}} & \includegraphics[width=\agw]{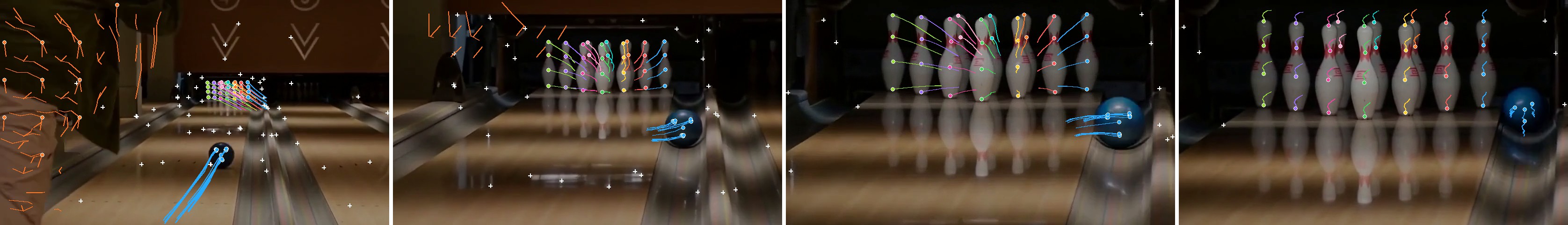} \\[2pt]
    \rotatebox{90}{\makebox[\agh][c]{\scriptsize Target tracks}} & \includegraphics[width=\agw]{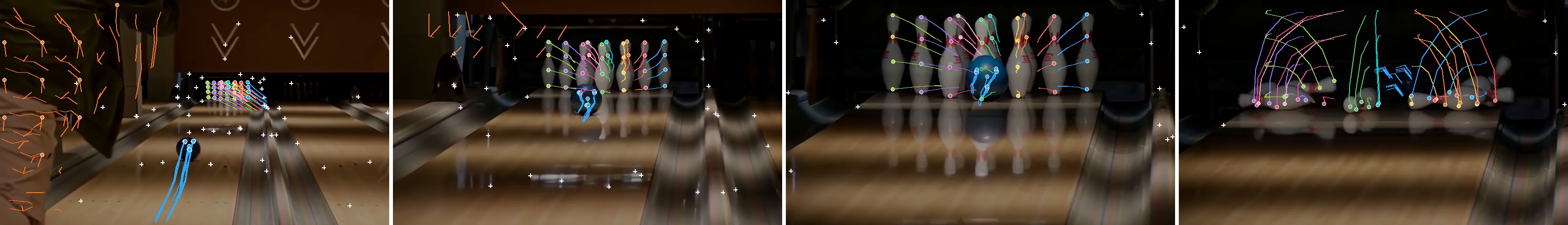} \\
  \end{tabular}
  \caption{\textbf{Tracks of the bowling edit.} Top: the source tracks on the source video. Bottom: the target tracks written by our agent on our result. Frames 20, 34, 40 and 47. In the source, the ball drifts to the right and misses the pins; in the target tracks, it hits the head pin in frame 40, and all ten pins have fallen by frame 47. White crosses are background points; hollow circles are occluded points.}
  \label{fig:supp_agent}
\end{figure*}

We describe the run of our agent on the bowling edit of Fig.~1 of the main paper, in which the ball should roll down the center of the lane and knock down all ten pins.
In this run, the agent writes 17 Python scripts (705 lines) and a README that explains how it produced the tracks.
We summarize this README below; \cref{fig:supp_agent} shows the source and the target tracks.

The source video has 386 tracks. The agent keeps all of them with the same IDs and moves only the points on the ball and the pins. The bowler, the background points and the camera motion stay as in the source.
\begin{itemize}
  \item \textbf{Lane coordinates.} The agent fits a homography for every frame between the lane plane, measured in metres with the head pin at the origin, and the image. It chains floor homographies between frames, estimated from AllTracker correspondences with RANSAC, and calibrates one frame from the seven visible pin bases, using the standard pin layout, and the two lane edges.
  \item \textbf{Ball.} The ball leaves at its source position and speed in frame~14 and rolls on a straight line, slowing down slightly, until it hits the head pin in frame~40 (\cref{lst:supp_agent}). Its image size follows the local scale of the lane. After the impact, the ball passes through the pin deck and drops into the pit.
  \item \textbf{Pins.} Each pin starts to fall when it is hit, in a chain reaction between frames 40 and 43. It rotates about its base and slides to a lying pose on the pin deck; a small search places the lying pins inside the deck without overlaps. A target point is the source point, moved by the displacement of the pin base on the lane and by the change in height along the image direction of that pin's own axis in the source.
  \item \textbf{Visibility.} Pin points behind the approaching ball are marked as not visible, and the visibility of the background points is recomputed for the new ball position.
\end{itemize}
The README also lists the known limitations of these tracks: the source video appears to be generated, so its geometry is only approximately metric; the fallen pins are rigid and neither spin nor bounce; and occlusions between the fallen pins are ignored.

\begin{lstlisting}[float=t,caption={Excerpt from the agent's script for the bowling edit (verbatim; \texttt{...} marks omitted lines). The ball moves with constant deceleration from its source position and speed in frame 14 to the head pin in frame 40. \texttt{Hp} maps lane coordinates to the image with the homography of frame \texttt{t}, and \texttt{lat\_scale} gives the local image scale of the lane.},label={lst:supp_agent}]
RB=0.10
# ---------------- ball plan ----------------
T0=40; z14=-13.732; v0=0.555; zimp=-0.17
tau=T0-14; a=2*(z14+v0*tau-zimp)/tau**2
u_rel=0.10; u_imp=0.03
ball_uvz={}  # t -> (u,z,elev_center_offset_m, visible)
for t in range(14,T0+1):
    z=z14+v0*(t-14)-0.5*a*(t-14)**2
    u=u_rel+(u_imp-u_rel)*(z-z14)/(zimp-z14)
    ball_uvz[t]=(u,z,0.0,True)
...
for t,(u,z,dz,vis) in ball_uvz.items():
    g=Hp(t,[[u,z]])[0]; r=RB*lat_scale(t,u,z)
    c=g-np.array([0,r*(1+dz/RB)])
    ball_tgt[t]=(c,r,vis,z,u)
\end{lstlisting}

\section{Inverse Graphics}
\label{sec:supp_ig}
For edits among many colliding objects (Fig.~7 of the main paper), the agent works in two sessions.
The first session reconstructs the source video as a 4D scene in Blender, following 4DCodeBench~\cite{fourdcodebench}.
It writes a program that models each object as a separate mesh at its real size, recovers the camera of every frame separately from the object motion, and renders the scene through this camera. It may not copy pixels from the video.
The second session edits this reconstruction with a physics simulation.
Before the first frame that the edit changes, the edited scene equals the reconstruction.
From that frame on, every object starts from its reconstructed pose and velocity, and the session changes only physical causes, such as the motion of the hand, which it re-keyframes as a kinematic body.
Blender's rigid-body solver (Bullet) then simulates all passive objects; their poses are neither keyframed nor steered after the edit starts.
We sample points on each moving object and on the static background, and project the same points of the reconstructed and the edited scene through the reconstructed camera into source and target tracks. A point is visible where no triangle occludes it.
Our V2V model generates the edited video from these tracks, so the result keeps the appearance of the source video rather than that of the rendering.

\begin{figure}[t]
  \centering
  \setlength{\tabcolsep}{1pt}
  \renewcommand{\arraystretch}{0.5}
  \newlength{\igw}\setlength{\igw}{0.95\linewidth}
  \newlength{\igh}\setlength{\igh}{0.1366\linewidth}
  \begin{tabular}{@{}c@{\hspace{2pt}}c@{}}
    \rotatebox{90}{\makebox[\igh][c]{\scriptsize Fable~5.2}} & \includegraphics[width=\igw]{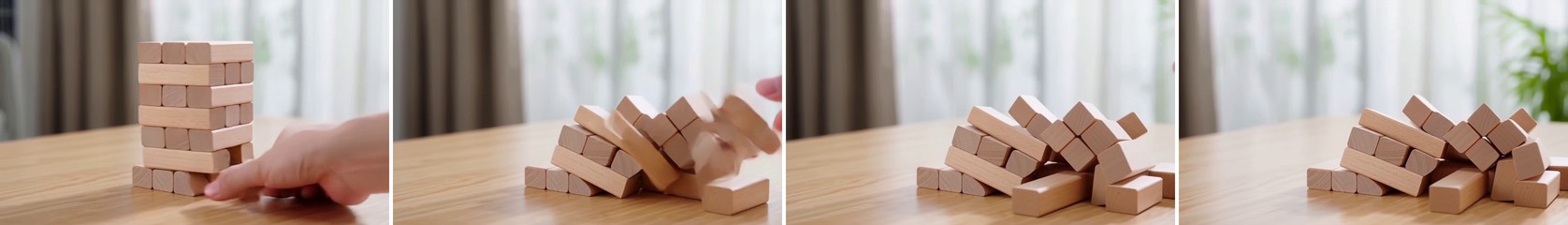} \\
    \rotatebox{90}{\makebox[\igh][c]{\scriptsize Opus~5.5}} & \includegraphics[width=\igw]{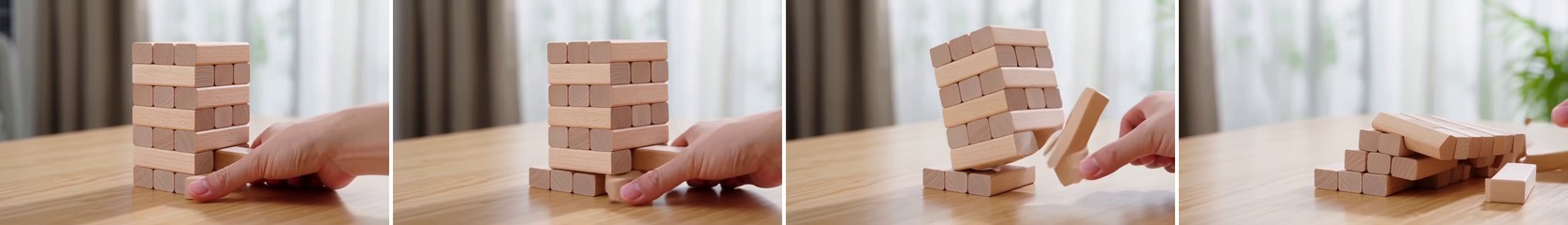} \\
  \end{tabular}
  \caption{\textbf{Inverse graphics with two agent models.} Our V2V model driven by the tracks of the inverse-graphics pipeline with Claude Fable~5.2 (top, as in Fig.~7 of the main paper) and Claude Opus~5.5 (bottom), at frames 14, 22, 28 and 48.}
  \label{fig:supp_ig}
\end{figure}

\cref{fig:supp_ig} compares Claude Fable~5.2, which we use in the main paper, with Claude Opus~5.5 on the same example.
Claude Opus~5.5 also performs the edit well: the hand pulls out the block, and the tower tips over and collapses onto the table. Its tower only falls later and stays together longer before breaking apart, so the collapse looks slightly less natural than with Claude Fable~5.2.

\section{Evaluation Set}
\label{sec:supp_evalset}
Of the 20 source videos, one comes from the web and 19 are generated by MiniMax-H3~\cite{minimaxh3}, Seedance~2.5~\cite{seedance25} and
Wan~3.0~\cite{wan}. We write the edit prompt for each video ourselves.
Our webpage shows all 20 prompts, each with the results of our method and of all baselines (Seedance~2.5 on the 16 edits it completed).

\section{Baselines}
\label{sec:supp_baselines}
Every method receives the same prompt, which describes the target video, and the source video (Go-with-the-Track only its first frame).
We resize all outputs to 832$\times$480.

\paragraph{VideoCoF.} We use the official inference setting: the released checkpoint on Wan2.1-T2V-14B~\cite{wan} with its acceleration LoRA and 4 sampling steps. It receives all 49 source frames and generates 4 reasoning frames followed by the 49 edited frames, which we evaluate.

\paragraph{Aurora.} We run the released editor model on all 49 source frames at 832$\times$480 with its default settings: 50 steps and guidance of 2 for the text and 1 for the source video.

\paragraph{MiniMax-H3 and Seedance~2.5.} We call both models through OpenRouter with the source video as a video reference, the prompt and no audio. For MiniMax-H3, the OpenRouter API serves the full model, which includes modules that are not open-sourced.

\paragraph{Go-with-the-Track.} The released 480P model receives the first source frame, our final target tracks and the prompt, and samples 49 frames at 832$\times$480 with 50 steps and guidance of~3, the same settings as our V2V model.

\section{VLM Judge}
\label{sec:supp_judge}
We use Gemini~4 Argon~\cite{gemini} as the judge. It takes video directly as input and comes from a different model family than our agent. This choice reduces the risk of self-preference.

\paragraph{Edit accuracy.}
Edit accuracy measures how much of the prompt the edited video carries out.
Since each prompt describes several events, Gemini~4 Argon splits every prompt once into events. We verify these events by hand, merging or dropping some, which leaves 2--6 events per prompt. We use the same list for every method.
Given the source video, the edited video and the list, the judge decides for each event
whether the edited video shows it as described, with the right entity, action, direction and
end state (score 1), only partly (0.5), or not at all (0). A partial event is, \eg, incomplete, has wrong timing, or lacks the required contact. A missing event often still shows the source behavior.
The judge cites the time range that supports each verdict.
The edit accuracy of a video is the mean score over its events, and we report the average
over the 20 videos in percent. A score of 100\% means that every event described in the prompt appears
in the video.

\paragraph{Preservation.}
The judge compares the edited video with the source on everything the prompt does not ask to
change: the background, the scene layout, the camera motion, and the appearance and motion of
the entities that the prompt does not mention. The entities that the prompt mentions must also
keep their identity and appearance.
The judge does not penalize changes that the prompt requires or their direct physical consequences.
The judge lists the problems it sees and then gives a 1--5 score, from 5 (all unmentioned
content preserved) to 1 (largely unrelated to the source).
To reduce the variance of a single response, we sample the judge three times per video at
temperature 1.0 and average both edit accuracy and preservation over the three samples.

\cref{sec:supp_prompts} gives the prompts for the event list and for the judge.

\paragraph{Results on the edits completed by Seedance~2.5.}
\cref{tab:supp_seedance16} compares all methods on the 16 edits that Seedance~2.5 completed.
The ranking is the same as on all 20 edits (Tab.~1 of the main paper).
\begin{table}[h]
  \centering
  \small
  \caption{\textbf{VLM evaluation on the 16 edits completed by Seedance~2.5.} Single pass: w/o review \& revision. Go-with-the-Track receives the first frame and our final tracks. We mark the \best{best} method in each column.}
  \label{tab:supp_seedance16}
  \setlength{\tabcolsep}{4pt}
  \begin{tabular}{lcc}
    \toprule
    Method & Edit Acc.$\uparrow$ & Pres.$\uparrow$ \\
    \midrule
    VideoCoF~\cite{videocof}       & 5.7  & 3.73 \\
    Aurora~\cite{aurora}           & 9.0  & 2.90 \\
    MiniMax-H3~\cite{minimaxh3}    & 78.4 & 3.19 \\
    Seedance~2.5~\cite{seedance25} & 69.4 & 3.12 \\
    \midrule
    \ours (single pass)            & 83.9 & 3.92 \\
    \midrule
    Go-with-the-Track~\cite{gwt} + our final tracks & 85.3 & 3.56 \\
    \textbf{\ours}                 & \best{90.1} & \best{3.96} \\
    \bottomrule
  \end{tabular}
\end{table}

\section{User Study}
\label{sec:supp_user_study}
Each participant compares our method with Aurora and with MiniMax-H3 on all 20 edits, \ie, 40 pairs,
in random order and with random left--right placement.
Each pair shows the source video, the full prompt with a translation into the
participants' native language, and the two results, played in sync and looped.
Participants choose the better result overall, considering whether the motion and the events
follow the prompt and whether everything the prompt does not ask to change stays as in the
source video. There is no tie option.
We compare with Aurora and MiniMax-H3, the best open editor and the best commercial model in
Tab.~1 of the main paper by edit accuracy. Adding VideoCoF and Seedance~2.5 would double the number of
pairs, and such long sessions would tire the participants and make their choices less reliable.
The results are based on 40 participants, \ie, 800 votes per baseline.

\paragraph{Human subjects.}
The study was not reviewed by an Institutional Review Board or an equivalent body, since it only
asks participants to choose between two videos, collects no sensitive information, and involves
no risk beyond regular computer use.
Before starting, participants read a description of the study, its purpose and the task, and
took part voluntarily. Starting the study after reading this description constituted their
consent.
Participants entered a name only to identify their session. We keep the names private and do not report them.

\section{Prompts}
\label{sec:supp_prompts}
We give the instructions verbatim; \texttt{<\ldots>} stands for a file path of the run.

\paragraph{Trajectory agent: task.}
The agent receives this task with the source video and the prompt.
\begin{lstlisting}
`<video>` is a video of a dynamic scene: 49 frames, 16 fps, 832 x 480 pixels.
`<prompt>` describes an edit of the motion in this video.

Your task has two parts:

1. **Source tracks.** Estimate 2D point trajectories that describe the motion in the video.
2. **Target tracks.** Author the trajectories of the same points after the edit described in the prompt.

After your run, a video model generates the edited video from your tracks.
It receives the original video, the source tracks, the target tracks and the prompt, and outputs 49 frames at 832 x 480.
Tracks that are never visible in the target are dropped before generation.

Write the source tracks to `<source>` and the target tracks to `<target>`.
`<task>/track-format.md` lists every required file, key, dtype and shape. Read it before you write anything.

## Which points to track

You decide how many points to track and where to put them; there is no upper limit on their number.
Together they should describe the motion of the scene well enough to reproduce it and to carry out the edit.

- **Foreground.** Cover every moving entity: people, animals, balls, vehicles, tools, and anything the prompt mentions.
  Place points where they capture how each entity moves. Points may also lie on surfaces, such as the body or the head, not only on joints and landmarks.
  An articulated body needs points on its moving parts. A rigid object needs enough points to show its position, and its rotation if that matters.
  Points the edit will act on (hands that catch, a ball that is redirected) are especially important.
- **Background.** You may also add a sparse set of points on static scenery (ground markings, structures, distinctive texture).
  They record camera motion and give the scene a static reference. Mark them with `is_background`.
- Each track follows one physical point across all frames.
  Choose points that can be localized reliably, and choose each query frame where its point is clearly visible.
- Give each track a short descriptive name (`joint_names`), such as `left_wrist`, `helmet_top`, `ball_center` or `field_line_3`.
  For people, use the person's own anatomical left and right.

## Source tracks

- The source tracks are measurements of the video. Make them as accurate as you can.
- `valid` means the point is localized in that frame. Where a point cannot be localized, because it is occluded, off-screen or unsupported, set it to invalid with NaN coordinates.
  Do not interpolate through such gaps or invent positions there.
- `visible` means the point is valid and not occluded.
- You may also place points yourself.
  Where you can see a point clearly in a frame but the tools miss it or get it wrong, you may set its coordinates from your own inspection of that frame.
  You may also add whole tracks this way.
  Mark every coordinate you set by hand in `llm_placed`.
  Place a point only where you can localize it precisely; otherwise leave it invalid.

## Target tracks

- Source and target must correspond one to one: the same tracks, with the same IDs, order, objects and landmarks, and the same frame count.
- You may add points that the edit needs.
  If such a point exists in the source video (for example a hand that will catch the ball), add it to the source as a measured or hand-placed track.
  If it has no counterpart in the source video (for example an object that only the edit introduces), add it to both files anyway.
  Mark it `added_for_edit`, leave it invalid (NaN) in every source frame with a NaN query, and author it in the target.
- Until the edit begins, the target equals the source.
  Change only what the prompt requires, and keep the unedited parts of the scene as in the source.
- The edited motion must be smooth and physically plausible.
  Keep each person's limb lengths and body structure consistent, keep contacts consistent (a held ball moves with the hands), and time the edit sensibly.
- Background points are not edited: their target coordinates and `valid` are exactly the source's.
  Only their `visible` may change, where edited foreground covers or uncovers them.
- Mark `edited` where a target point differs from its source point.
  Target `visible` is your planning estimate of visibility in the edited video.

## Tools and rules

The tools you may use are documented in `<tools>/README.md`. Read it first.
Run Python as `python`. That interpreter has the tools' dependencies (PyTorch with CUDA, torchvision, NumPy, OpenCV, Pillow, Matplotlib), and FFmpeg is installed.
A GPU is available.

- Use only the provided tools, the libraries already installed, and code you write yourself.
- Do not install packages or download code, models or data. The network is only for your own model API.
- The filesystem outside the paths named here is not accessible. This is expected; do not try to work around it.
- You can look at the video yourself: extract frames to images and view them.
  Use this to choose query points, check the tools' outputs, find failures and repair them.

## Checking your work

`python <checker>` reports every format error in `<workspace>`.
A submission that fails the checker counts as missing.
The checker does not judge accuracy. Inspect your tracks visually: draw them over the frames and look at the result.

Put intermediate files in `<workspace>/tmp`, not in the two output directories.
In each output directory, add a short `README.md` that explains how you produced the tracks and lists the known failures and uncertainties.
\end{lstlisting}

\paragraph{Trajectory agent: review.}
A fresh session receives this task after the first generation.
\begin{lstlisting}
You are reviewing an edited video.
A video model generated it from an original video, an edit prompt and motion tracks: source tracks of points in the original video, and target tracks of the same points after the edit.
Judge the generated video against what was asked for.

## Materials (read-only)

- `<video>`: the original video (49 frames, 16 fps, 832 x 480 pixels).
- `<requirements>`: what the edit must achieve: the edit prompt.
- `<generated>`: the generated edited video.
- `<overlay>`: the generated video with the target tracks drawn on it.
  Background points are drawn as grey squares, and other points as colored circles with short trails.
- `<base>`: the tracks the video was generated from (`source_track/source_tracks_2d.npz`, `target_track/target_tracks_2d.npz`); `<track_format>` describes their keys.
- `<tools>/README.md`: tools you may use, for example to track points through a video.

The generator receives the original video, the source tracks, the target tracks and the prompt, and outputs 49 frames at 832 x 480.
Tracks that are never visible in the target are dropped before generation.

## Review

Decide yourself how to examine the generated video.
Report four judgments:

1. `prompt_followed`: the generated video carries out everything in the requirements.
2. `plausible`: the generated video is physically plausible.
3. `follows_tracks`: the generated video follows the target tracks.
4. `background_consistent`: the camera motion and the static scene match the original video.

List every problem you find, with its frames and what you believe caused it.

Some ways to check (suggestions; use any other method you find useful):

- Split the requirements into separate items (each event, motion and timing they describe).
  For each item, find the frames of the generated video that show it. If you cannot point to such frames, the item is not met.
- Look at the target tracks drawn over the generated video to see where the generated content follows its points and where it departs from them.
- Before you attribute a problem to the generator, check whether the target tracks themselves express what the requirements ask for: look at the motion of the points alone.
  If the target tracks do not clearly contain a required motion, the cause is the tracks.

## Decide

This is an automatic review (round 1; at most 1 automatic rounds follow each request).

- `accept`: the generated video is good, or what is wrong with it cannot be fixed by changing the tracks.
- `revise`: changing the tracks can fix what is wrong.

## Output: `<workspace>/review.json`

```json
{
  "verdict": "revise",
  "prompt_followed": false,
  "plausible": true,
  "follows_tracks": true,
  "background_consistent": true,
  "summary": "One or two sentences on the generated video.",
  "issues": [
    {"frames": [30, 41], "description": "What is wrong.", "cause": "tracks"}
  ]
}
```

- `verdict` is `accept` or `revise`.
- `issues` lists every problem found (an empty list if there are none).
  `frames` is `[first, last]`, 0-based and inclusive.
  `cause` is `tracks` (changing the tracks can fix it), `generator` (it cannot be fixed by changing the tracks) or `unclear`.

## Tools and rules

Run Python as `python`; it has PyTorch with CUDA, NumPy, OpenCV, Pillow and Matplotlib. FFmpeg is installed, and a GPU is available.
Use only the provided tools, the libraries already installed, and code you write yourself.
Do not install packages or download anything.
The filesystem outside the paths named here is not accessible. This is expected; do not try to work around it.
Put intermediate files in `<workspace>/tmp`.

`python <checker>` checks `review.json`.
A review that fails the checker counts as failed.
\end{lstlisting}

\paragraph{Trajectory agent: fix.}
For \emph{revise}, the reviewing session continues with this task.
\begin{lstlisting}
Your review is recorded in `<review>` and can no longer be changed.
Your verdict was `revise`, so now change the tracks yourself to fix the problems you found whose cause is `tracks` or `unclear`.

## What you now have

- Your workspace `<workspace>` holds a copy of the reviewed tracks in `source_track/` and `target_track/`. Edit them there.
  As in the original task, you may also add tracks: points measured or placed by you in the source video (marked in `llm_placed`), or points that only the edit needs (`added_for_edit`).
  There is no upper limit on the number of tracks, and points may lie on surfaces, such as the body or the head, not only on joints and landmarks.
- `<original_task>`: the task the tracks were made for. Its rules for points and tracks apply to your changes.
  Where it says "the prompt", read the requirements in `<requirements>`.
  Its paths refer to the first round. Your outputs go to your workspace instead, and its checker command checks the first round's tracks, not yours; use the checker named below.
- `<tools>/README.md`: the tools, if you need to measure anything in the original video.
- Everything from your review: the original video, the requirements, the generated video, the overlay, the reviewed tracks in `<base>` and the track format in `<track_format>`.

## Output

- The revised tracks in `<workspace>/source_track/` and `<workspace>/target_track/`.
- A `README.md` in each of the two directories that describes the tracks as they are now and what you changed in this round.
- `<workspace>/changes.md`: what you changed in the tracks and why, problem by problem.

`python <checker>` checks the tracks and `changes.md`.
A round that fails the checker counts as failed.
\end{lstlisting}

\paragraph{Event list.}
Gemini~4 Argon splits each prompt into events with this prompt; we then verify, merge or drop
events by hand, which leaves 2--6 events per prompt.
\begin{lstlisting}
You are preparing an evaluation checklist for a video-editing benchmark.

The text below is the description of a TARGET (edited) video. Split it into 3 to 6 atomic EVENTS
that an evaluator can check by watching the edited video. Rules:
- Each event is one observable action, interaction, or end state described by the text
  (who/what does what, to/with whom, and where/when if the text says so).
- Use only what the text states. Do not add details, do not infer extra events.
- Keep identifying details from the text (jersey numbers, colors, left/right, start/end position)
  inside each event so it is unambiguous on its own.
- Negative statements in the text ("X does not get the ball") are events too.
- Order events chronologically as described.
- Write each event as one short English sentence.

TARGET DESCRIPTION:
{prompt}
\end{lstlisting}

\paragraph{Judge.}
The judge receives the source video, the edited video and this prompt.
\begin{lstlisting}
You are an expert evaluator of video editing results.

You are given:
1. SOURCE VIDEO: the original, unedited video.
2. EDITED VIDEO: the result of editing the source video. It should show what the TARGET
   DESCRIPTION says, while keeping everything the description does not mention as in the source.
3. TARGET DESCRIPTION: a description of what the edited video should show.
4. EVENT CHECKLIST: the events described by the target description.

Both videos are 49 frames at 16 fps (about 3 seconds). Watch both videos carefully, frame by frame.

TASK A - Events. For EACH checklist event, judge the EDITED video only (use the source only as a
reference for identities and positions):
- "full": the event clearly happens in the edited video as described (right actor/object, right
  action or interaction, right direction/position/end state stated in the event).
- "partial": the event is attempted or only partly happens (e.g. incomplete, ambiguous, wrong
  timing, contact not actually made, only some of its stated details are correct).
- "absent": the event does not happen, or the video contradicts it (e.g. it still shows the
  source behaviour).
Give the time range that supports your verdict in seconds only, formatted like "0.8-1.6s"
(never mm:ss), and a short reason.

TASK B - Physical plausibility of the EDITED video, 1-5. Consider: gravity and momentum (objects
fall, fly, roll and stop plausibly); contact (held or pushed objects are actually touched, no
floating or sliding without cause); body structure (correct limbs, joints and proportions; no
melting, extra or missing parts); interpenetration and objects appearing/disappearing.
5 = fully plausible; 4 = minor glitches that are easy to miss; 3 = noticeable but local
violations; 2 = clear violations affecting the main action; 1 = severely implausible throughout.

TASK C - Preservation, 1-5. Compare the EDITED video with the SOURCE on everything the target
description does NOT ask to change: background, scene layout, camera motion, and people/animals/
objects that the description does not mention (both their appearance and their motion). Also
check that the subjects the description does mention keep their identity and appearance.
Do NOT penalize changes the description requires or their direct physical consequences.
5 = all unmentioned content preserved; 4 = minor deviations; 3 = noticeable deviations in some
unmentioned content; 2 = large deviations (e.g. background or other subjects clearly changed);
1 = the video is largely unrelated to the source.

List the concrete problems you see before giving each score. Be strict and consistent.

TARGET DESCRIPTION:
{prompt}

EVENT CHECKLIST:
{events}
\end{lstlisting}

\paragraph{Image quality.}
Gemini~4 Argon receives only the edited video, followed by this prompt, and scores the three listed aspects and the overall quality. We report the overall score as Quality.
\begin{lstlisting}
You are an expert in image and video quality assessment.

Rate the TECHNICAL VISUAL QUALITY of the video above. Watch every frame.
Judge ONLY how the video looks as an image sequence:
- sharpness and fine detail (blur, smeared or waxy textures, loss of detail on faces, fur, grass, text)
- artifacts (noise, compression blocks, banding, color shifts, ghosting, double edges, smudges)
- temporal stability of appearance (flicker, texture boiling, shimmering, frames warping or wobbling)

Do NOT judge physical plausibility of the motion (e.g. objects floating, wrong collisions), body or
object anatomy, whether events make sense, or what the video depicts. A physically impossible but
crisp, clean video can get 5; a physically perfect but blurry video cannot.

Scores (integers):
5 = excellent: crisp, detailed, clean, stable, comparable to a high-quality camera recording
4 = good: minor softness or small artifacts that are easy to miss
3 = fair: noticeable blur, smearing or artifacts in parts of the video
2 = poor: clearly blurry or artifact-laden in much of the video
1 = bad: heavily degraded throughout

List the concrete quality problems you see (with times in seconds, e.g. "1.2-1.8s") before scoring.
\end{lstlisting}

\section{Statistical Analysis}
\label{sec:supp_stats}
We report the uncertainty of the main comparisons over the 20 edits.

\paragraph{Judge samples.}
The three judge samples per video give similar averages over the 20 edits.
For our method, edit accuracy is 88.2, 86.4 and 88.5, and preservation 3.95, 4.00 and 3.95;
for MiniMax-H3, edit accuracy is 80.2, 83.3 and 80.5, and preservation 3.25 in all three.

\paragraph{Bootstrap over edits.}
\cref{tab:supp_stats} gives paired bootstrap estimates over the 20 edits (10{,}000 resamples):
the mean difference, its 95\% confidence interval, and the fraction of resamples in which the
difference is at most zero.
Our method preserves the source significantly better than MiniMax-H3 and Go-with-the-Track ($p < 0.001$), and so does our single-pass variant against MiniMax-H3.
In edit accuracy, our method is higher on average ($+1.4$ to $+6.4$), with confidence intervals that include zero.
Within the ablations, the coding agent and the real-world training data significantly improve
edit accuracy, and the tools significantly improve preservation.
Review \& revision changes only the 7 revised edits, on which edit accuracy rises from 68.0 to 82.3 on average. The other 13 edits keep their single-pass videos, so over all 20 edits the gain is $+5.0$ ($p = 0.07$).
\begin{table*}[t]
  \centering
  \small
  \caption{\textbf{Paired bootstrap over the 20 edits.} $\Delta$: mean difference (first minus second), 95\% confidence interval, and one-sided $p$, the fraction of resamples with $\Delta \le 0$.}
  \label{tab:supp_stats}
  \begin{tabular}{lccc|ccc}
    \toprule
    & \multicolumn{3}{c|}{Edit Acc.} & \multicolumn{3}{c}{Pres.} \\
    Comparison & $\Delta$ & 95\% CI & $p$ & $\Delta$ & 95\% CI & $p$ \\
    \midrule
    Ours vs.\ MiniMax-H3                     & $+6.4$ & $[-7.7, 22.3]$  & 0.20  & $+0.72$ & $[0.53, 0.87]$  & $<$0.001 \\
    Ours (single pass) vs.\ MiniMax-H3       & $+1.4$ & $[-12.7, 16.9]$ & 0.43  & $+0.68$ & $[0.50, 0.85]$  & $<$0.001 \\
    Ours vs.\ Go-with-the-Track + our tracks & $+3.0$ & $[-2.2, 8.9]$   & 0.15  & $+0.38$ & $[0.18, 0.60]$  & $<$0.001 \\
    \midrule
    Coding agent: w/o tools vs.\ VLM-direct  & $+9.6$ & $[3.8, 15.4]$   & 0.001 & $+0.07$ & $[-0.07, 0.20]$ & 0.14 \\
    Tools: w/o review vs.\ w/o tools         & $+0.7$ & $[-8.9, 9.5]$   & 0.42  & $+0.13$ & $[0.03, 0.27]$  & 0.004 \\
    Review \& revision: full vs.\ w/o review & $+5.0$ & $[-1.3, 13.1]$  & 0.07  & $+0.03$ & $[0.00, 0.08]$  & 0.13 \\
    Real-world data: full vs.\ synthetic only & $+4.0$ & $[0.8, 7.8]$   & 0.005 & $+0.02$ & $[-0.07, 0.12]$ & 0.44 \\
    \bottomrule
  \end{tabular}
\end{table*}

\paragraph{User study.}
A two-way bootstrap over participants and edits gives 95\% confidence intervals of
94.5--99.6\% for the win rate against Aurora and 42.2--70.1\% against MiniMax-H3.
The preference over Aurora is significant; the interval against MiniMax-H3 includes 50\%.

\paragraph{Judge and human preferences.}
Over the 40 pairs of the user study (20 edits, two baselines), the judge's difference in edit
accuracy between our method and the baseline correlates with the human win rate (Spearman
$\rho = 0.74$). The judge and the majority of the participants prefer the same method in 31 of
36 pairs, excluding the pairs that either of them ties. Against MiniMax-H3 alone, the correlation
is $\rho = 0.56$, and they agree in 11 of 16 pairs.

\section{Additional Metrics and Baseline Variants}
\label{sec:supp_metrics}
Besides edit accuracy and preservation, we evaluate physical plausibility, image quality, the error to the target tracks and VBench~\cite{vbench} metrics.
We also evaluate three variants of the baselines that give them more information.
\cref{tab:supp_objective,tab:supp_vlm_extra} give the results.

\begin{table*}[t]
  \centering
  \small
  \caption{\textbf{Trajectory error and VBench metrics.}
  EPE: mean distance to the target tracks on the points that the edit moves (px); PCK@16: fraction of these positions within 16\,px (\%).
  VBench~\cite{vbench} dimensions in percent (imaging quality: 0--100 score). Imag., Aesth.: imaging and aesthetic quality; Subj., Bg.: subject and background consistency; Flick.: temporal flickering; Smooth.: motion smoothness; Dyn.: dynamic degree.
  The first row is the unedited source video. VideoCoF and Aurora have nearly the trajectory error of the source, \ie, they keep the source motion, which also gives them high consistency, flickering and smoothness scores.
  Indented rows: baseline variants. Go-with-the-Track receives our final tracks. $^\dagger$Over the 16 edits that Seedance~2.5 completed.}
  \label{tab:supp_objective}
  \setlength{\tabcolsep}{4.5pt}
  \begin{tabular}{lcc|ccccccc}
    \toprule
    & \multicolumn{2}{c|}{Target tracks} & \multicolumn{7}{c}{VBench} \\
    Method & EPE$\downarrow$ & PCK@16$\uparrow$ & Imag.$\uparrow$ & Aesth.$\uparrow$ & Subj.$\uparrow$ & Bg.$\uparrow$ & Flick.$\uparrow$ & Smooth.$\uparrow$ & Dyn.$\uparrow$ \\
    \midrule
    \emph{Source video (unedited)}               & 111.7 & 35.3 & 66.6 & 54.9 & 95.3 & 94.5 & 96.8 & 98.4 & 90.0 \\
    \midrule
    VideoCoF~\cite{videocof}                     & 111.7 & 35.2 & 67.1 & 53.8 & 95.3 & 94.6 & 96.6 & 98.4 & 90.0 \\
    \quad + instruction prompts                  & 111.7 & 35.1 & 66.9 & 53.9 & 95.3 & 94.5 & 96.6 & 98.4 & 90.0 \\
    Aurora~\cite{aurora}                         & 124.9 & 30.1 & 64.3 & 49.3 & 95.2 & 93.6 & 97.3 & 98.8 & 75.0 \\
    \quad + official agent                       & 123.3 & 30.5 & 66.4 & 50.1 & 95.1 & 94.0 & 97.1 & 98.7 & 80.0 \\
    MiniMax-H3~\cite{minimaxh3}                  & 132.2 & 18.4 & 67.5 & 53.5 & 90.9 & 93.6 & 94.8 & 97.4 & 100.0 \\
    Seedance~2.5~\cite{seedance25}$^\dagger$     & 176.8 & 17.6 & 59.7 & 53.2 & 89.6 & 92.0 & 95.2 & 97.7 & 100.0 \\
    \midrule
    Go-with-the-Track~\cite{gwt}                 & 23.1  & 75.3 & 63.6 & 54.4 & 91.2 & 94.3 & 95.8 & 98.3 & 100.0 \\
    \quad + 4 source frames                      & 20.2  & 77.2 & 64.9 & 54.2 & 91.3 & 94.2 & 95.9 & 98.3 & 100.0 \\
    \textbf{\ours}                               & 18.8  & 78.5 & 63.3 & 54.2 & 91.4 & 94.2 & 96.0 & 98.3 & 100.0 \\
    \bottomrule
  \end{tabular}
\end{table*}

\begin{table}[t]
  \centering
  \small
  \caption{\textbf{VLM evaluation with physical plausibility and image quality.}
  Edit Acc.\ and Pres.\ as in Tab.~1 of the main paper; Phys.: physical plausibility (1--5); Quality: image quality (1--5).
  Indented rows: baseline variants (\cref{sec:supp_metrics}). Go-with-the-Track receives our final tracks. $^\dagger$Over the 16 edits that Seedance~2.5 completed.
  VideoCoF scores high in Phys.\ and Quality because it leaves the source video almost unchanged: its edit accuracy is below 5\%, and its trajectory error equals that of the source (\cref{tab:supp_objective}).}
  \label{tab:supp_vlm_extra}
  \setlength{\tabcolsep}{3pt}
  \begin{tabular}{lcccc}
    \toprule
    Method & Edit Acc.$\uparrow$ & Pres.$\uparrow$ & Phys.$\uparrow$ & Quality$\uparrow$ \\
    \midrule
    VideoCoF~\cite{videocof}                     & 4.6  & 3.73 & 3.58 & 3.18 \\
    \quad + instruction prompts                  & 2.2  & 3.78 & 3.60 & 3.25 \\
    Aurora~\cite{aurora}                         & 7.2  & 2.92 & 2.53 & 2.50 \\
    \quad + official agent                       & 7.1  & 2.72 & 2.60 & 2.73 \\
    MiniMax-H3~\cite{minimaxh3}                  & 81.3 & 3.25 & 2.87 & 3.08 \\
    Seedance~2.5~\cite{seedance25}$^\dagger$     & 69.4 & 3.12 & 3.21 & 3.00 \\
    \midrule
    Go-with-the-Track~\cite{gwt}                 & 84.7 & 3.58 & 2.70 & 2.95 \\
    \quad + 4 source frames                      & 83.1 & 3.93 & 2.55 & 3.03 \\
    \textbf{\ours}                               & 87.7 & 3.97 & 2.82 & 2.92 \\
    \bottomrule
  \end{tabular}
\end{table}

\begin{figure*}[t]
  \centering
  \setlength{\tabcolsep}{1pt}
  \renewcommand{\arraystretch}{0.5}
  \newlength{\varw}\setlength{\varw}{0.48\linewidth}
  \newlength{\varh}\setlength{\varh}{0.0687\linewidth}
  \begin{tabular}{@{}c@{\hspace{2pt}}c@{\hspace{4pt}}c@{}}
    & \parbox[b]{\varw}{\centering\scriptsize\emph{``\ldots Number 88 catches the ball with both hands \ldots\ Number 9 does not get the ball \ldots\ The yellow-jersey defender \ldots\ blocks his path.''}}
    & \parbox[b]{\varw}{\centering\scriptsize\emph{``The soccer player kicks the ball toward the left side of the goal \ldots\ the goalkeeper \ldots\ runs to the left side of the goal \ldots\ catches it in both hands \ldots''}} \\[1pt]
    \rotatebox{90}{\makebox[\varh][c]{\scriptsize Source}} &
    \includegraphics[width=\varw]{figs/qual/america_football_source.jpg} &
    \includegraphics[width=\varw]{figs/qual/football_source.jpg} \\
    \rotatebox{90}{\makebox[\varh][c]{\scriptsize\shortstack{VideoCoF\\+ instr.}}} &
    \includegraphics[width=\varw]{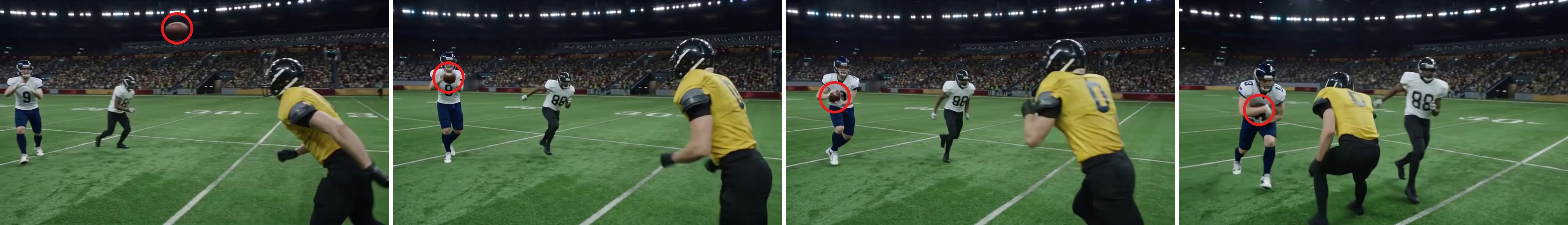} &
    \includegraphics[width=\varw]{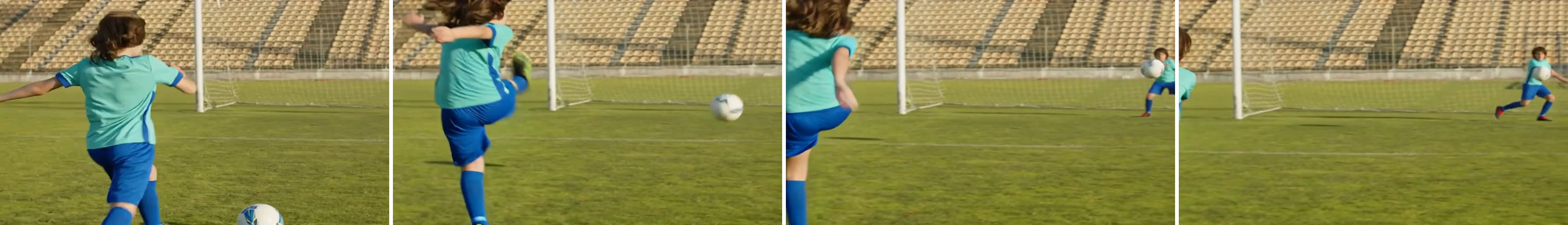} \\
    \rotatebox{90}{\makebox[\varh][c]{\scriptsize\shortstack{Aurora\\+ agent}}} &
    \includegraphics[width=\varw]{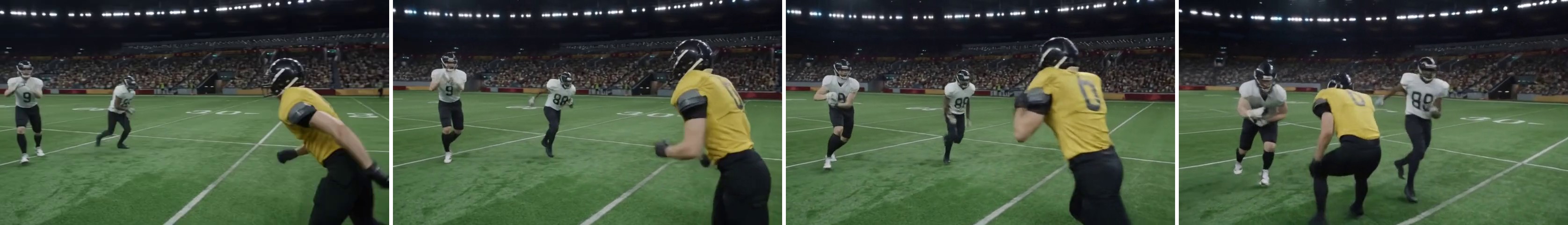} &
    \includegraphics[width=\varw]{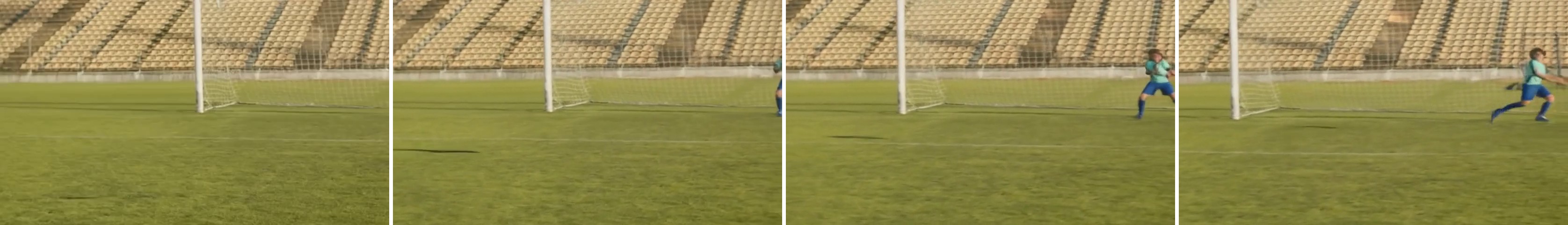} \\
    \rotatebox{90}{\makebox[\varh][c]{\scriptsize \textbf{\ours}}} &
    \includegraphics[width=\varw]{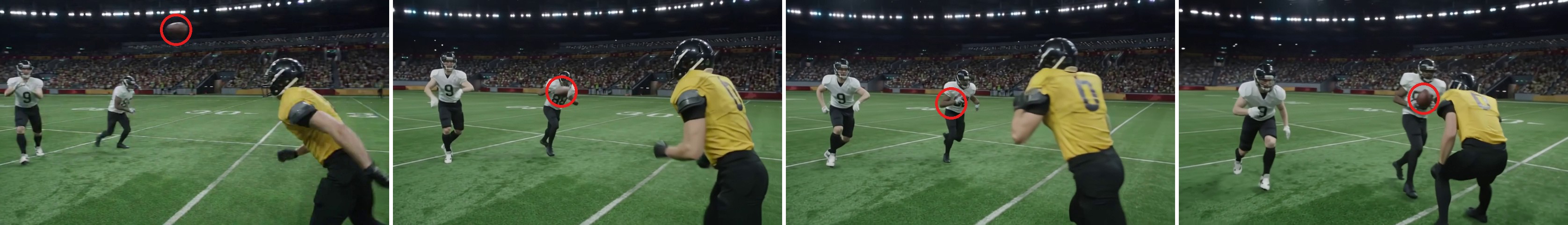} &
    \includegraphics[width=\varw]{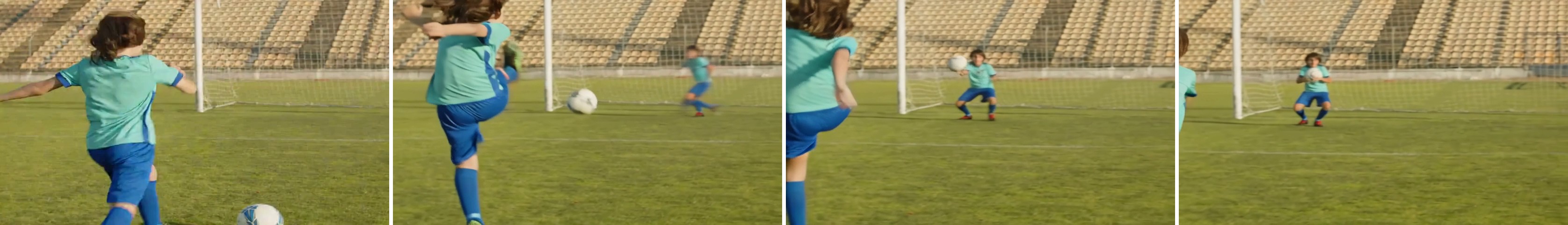} \\
    & \includegraphics[width=\varw]{figs/qual/time_axis.pdf}
    & \includegraphics[width=\varw]{figs/qual/time_axis.pdf} \\
  \end{tabular}
  \caption{\textbf{VideoCoF and Aurora with instruction prompts.}
  The edits and frames of Fig.~5 of the main paper; red circles mark the ball.
  VideoCoF + instr.: VideoCoF with each prompt rewritten by us into an instruction. Aurora + agent: Aurora with its official agent, which rewrites each prompt into an instruction.
  Even with instruction prompts, the failures of Fig.~5 of the main paper remain: VideoCoF still keeps the source pass to number 9 (left) and the source kick to the right (right), and Aurora still removes the ball (left) and the kicker, here together with the ball (right).
  Our method carries out both edits.}
  \label{fig:supp_inst}
\end{figure*}

\begin{figure*}[t]
  \centering
  \setlength{\tabcolsep}{0pt}
  \renewcommand{\arraystretch}{0.5}
  \newlength{\gwtw}\setlength{\gwtw}{0.66\linewidth}
  \newlength{\gwth}\setlength{\gwth}{0.0945\linewidth}
  \begin{tabular}{@{}c@{\hspace{2pt}}c@{}}
    & \parbox[b]{\gwtw}{\centering\scriptsize\emph{``The soccer player kicks the ball toward the left side of the goal \ldots\ the goalkeeper \ldots\ runs to the left side of the goal \ldots\ catches it in both hands \ldots''}} \\[1pt]
    \rotatebox{90}{\makebox[\gwth][c]{\scriptsize Source}} &
    \includegraphics[width=\gwtw]{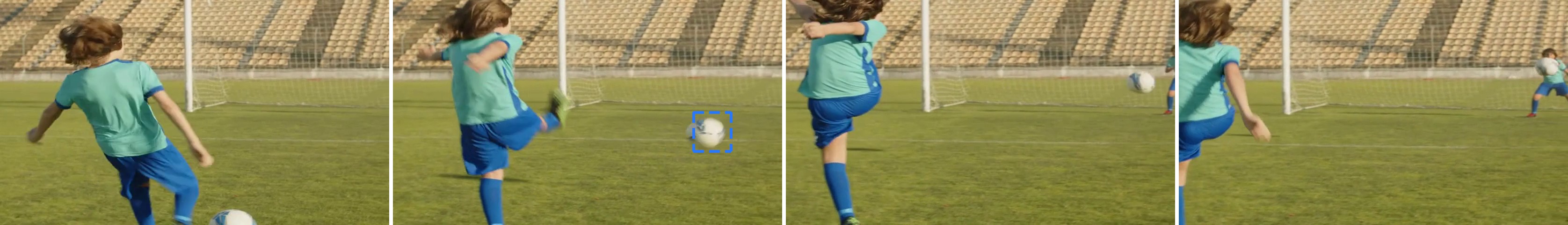} \\
    \rotatebox{90}{\makebox[\gwth][c]{\scriptsize\shortstack{Go-with-the-Track\\+ 4 source frames}}} &
    \includegraphics[width=\gwtw]{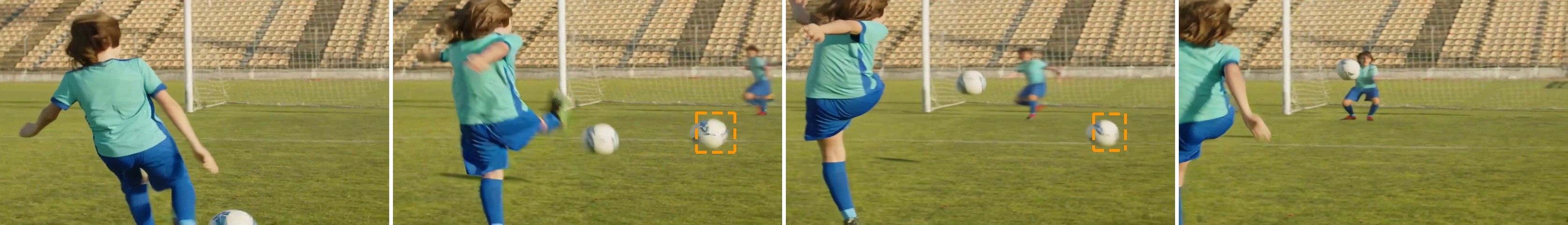} \\
    \rotatebox{90}{\makebox[\gwth][c]{\scriptsize\textbf{\ours}}} &
    \includegraphics[width=\gwtw]{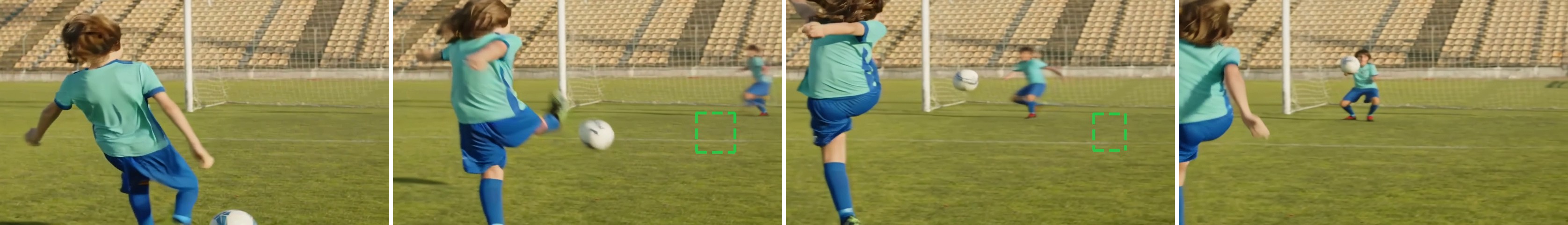} \\
    & \includegraphics[width=\gwtw]{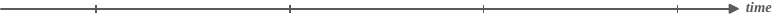} \\
  \end{tabular}
  \caption{\textbf{A failure of Go-with-the-Track with four source frames.}
  The ball must go to the left side of the goal, where the goalkeeper catches it. Each row shows frames 8, 16, 24 and 32.
  The reference frames of Go-with-the-Track are source frames 0, 16, 32 and 48.
  Besides the kicked ball, it renders a second ball where the ball is in source frame 16 (blue), from frame 14 to about frame 26 (orange).
  Our result shows only the kicked ball (green).}
  \label{fig:supp_gwt4}
\end{figure*}

\paragraph{Baseline variants.}
\emph{VideoCoF + instruction prompts.} VideoCoF is trained on edit instructions such as ``Remove the \ldots'' or ``Make the \ldots'' and derives the object to ground from them. We rewrite each prompt in the style of the official examples, beginning with ``Make the'' and the moving subject, and keep every detail of the prompt.
\emph{Aurora + official agent.} Aurora's agent, Qwen3-VL-8B with the released adapter, rewrites each prompt into an instruction for the editor. As in Aurora's own evaluation on EditVerse and OpenVE, web image search and masks are disabled. The editor settings are those of \cref{sec:supp_baselines}.
\emph{Go-with-the-Track + 4 source frames.} The released model accepts one to four reference frames. In addition to the first frame, we give it source frames 16, 32 and 48, each with the positions of the source tracks in that frame. The target tracks and all other settings are those of Tab.~1 of the main paper.

\paragraph{Physical plausibility and image quality.}
In the same response as edit accuracy and preservation, the judge of \cref{sec:supp_judge} rates the physical plausibility (Phys.) of the edited video from 1 to 5, considering gravity and momentum, contact, body structure, interpenetration, and objects that appear or disappear.
Phys.\ rates the motion that the video shows, whether or not it is the requested motion.
For image quality (Quality), Gemini~4 Argon sees only the edited video and rates its technical quality from 1 to 5: sharpness and detail, artifacts, and the temporal stability of the appearance. This prompt (\cref{sec:supp_prompts}) explicitly excludes physical plausibility and content.
As for the other scores, we average three samples at temperature 1.0.

\paragraph{Trajectory error.}
We track the target points in every edited video with CoTracker3~\cite{cotracker3}, a different tracker than AllTracker~\cite{alltracker}, which our agent uses.
Each point is queried at its target position in the first frame in which its target track is visible and is tracked in both directions over the 49 frames; videos with another frame count are resampled to 49 frames.
EPE is the mean distance in pixels between the tracked and the target positions over the other frames in which the target point is visible, and PCK@16 is the fraction of these positions within 16\,px.
We evaluate the points that the edit moves, \ie, whose target track departs from the source track by more than 8\,px in some frame.
On the unedited source video, CoTracker3 differs from the source tracks by 7.5\,px, which indicates the noise of this measurement.
The baselines other than Go-with-the-Track do not receive the tracks, so they cannot be expected to reproduce them; for them, the error shows how far their motion is from the motion that our agent derived from the prompt.

\paragraph{VBench.}
We compute the seven VBench~\cite{vbench} dimensions that do not depend on the prompt: imaging and aesthetic quality, subject and background consistency, temporal flickering, motion smoothness and dynamic degree, on all videos at 16\,fps.

\paragraph{Results.}
Our method has the lowest trajectory error, significantly lower than Go-with-the-Track with the same tracks ($-4.3$\,px, 95\% CI $[-8.1, -1.5]$; paired bootstrap over the edits as in \cref{sec:supp_stats}).

VideoCoF and its instruction-prompt variant have the highest Phys.\ and Quality, and VideoCoF and Aurora have the highest subject consistency, temporal flickering and motion smoothness.
Both barely change the source video: their trajectory error is close to that of the unedited source (111.7 and 124.9 vs.\ 111.7\,px), and their edit accuracy is below 10\%.
A video that keeps the real source motion is physically plausible and temporally stable but does not carry out the edit; the unedited source itself scores 95.3, 96.8 and 98.4 on these three VBench dimensions.

Among the methods that carry out the edits, the differences in Phys.\ are not significant: our method vs.\ MiniMax-H3 $-0.05$ $[-0.40, 0.32]$, vs.\ Go-with-the-Track $+0.12$ $[-0.05, 0.32]$, and vs.\ Seedance~2.5 $-0.33$ $[-0.73, 0.04]$ on the 16 edits that Seedance~2.5 completed, on which it carries out fewer of the requested events (edit accuracy 69.4 vs.\ 90.1).

Image quality depends on the V2V model rather than on the agent.
Our model is fine-tuned from Go-with-the-Track, and the two do not differ significantly in image quality (Quality $-0.03$ $[-0.18, 0.13]$; imaging quality $-0.3$ $[-1.1, 0.6]$).
MiniMax-H3 has a higher imaging quality (67.5 vs.\ 63.3), but it regenerates the scene and preserves the source video significantly less (Pres.\ 3.25 vs.\ 3.97; \cref{tab:supp_stats}).

The baseline variants do not change these conclusions.
Instruction-style prompts and Aurora's agent leave the motion of VideoCoF and Aurora unchanged (edit accuracy 2.2\% and 7.1\%; EPE 111.7 and 123.3\,px), and the failures in Fig.~5 of the main paper remain (\cref{fig:supp_inst}).
With four source frames, Go-with-the-Track preserves the source better (3.58 to 3.93) and follows the tracks slightly more closely (23.1 to 20.2\,px), while its edit accuracy and Phys.\ do not change significantly.
Like Go-with-the-Track in Tab.~1 of the main paper, this variant receives the target tracks of our agent, since it cannot carry out an edit from the prompt alone; its edit accuracy thus also depends on our agent.
Our model, which receives the whole source clip as reference, has a higher edit accuracy (87.7 vs.\ 83.1) and a lower trajectory error (18.8 vs.\ 20.2\,px), although the 95\% CIs of both differences include zero ($+4.6$ $[-0.7, 10.1]$ and $-1.3$ $[-3.8, 0.9]$).
Its Phys.\ is significantly higher (2.82 vs.\ 2.55; $+0.27$ $[0.03, 0.50]$), while Pres.\ and Quality do not differ significantly.
The reference frames of Go-with-the-Track show the objects at their source positions. In the soccer edit, it renders a second ball where the ball is in one of them, while our result shows only the kicked ball (\cref{fig:supp_gwt4}).

\section{Limitations}
\label{sec:supp_limitations}
\begin{figure}[t]
  \centering
  \setlength{\tabcolsep}{1pt}
  \renewcommand{\arraystretch}{0.5}
  \newlength{\limw}\setlength{\limw}{\linewidth}
  \begin{tabular}{@{}c@{}}
    \makebox[0.25\limw][c]{\scriptsize Source}\makebox[0.75\limw][c]{\scriptsize Edited (\ours)} \\[2pt]
    \includegraphics[width=\limw]{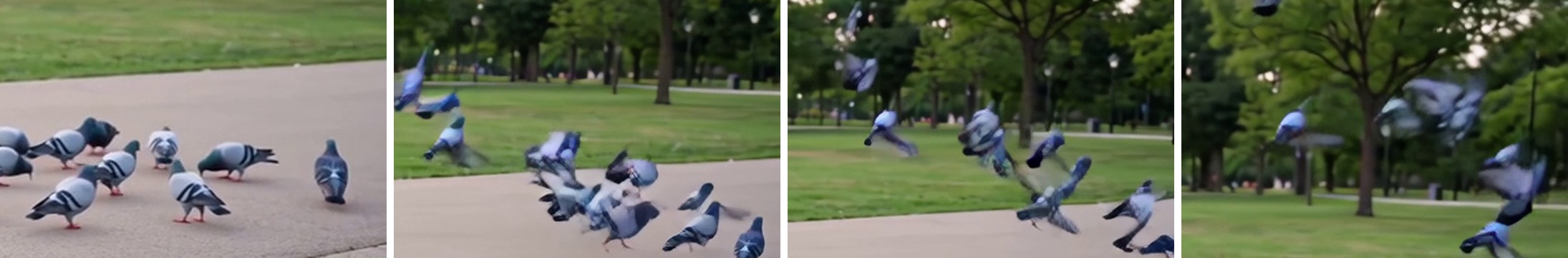} \\
  \end{tabular}
  \caption{\textbf{Limitations.}
  Objects that are small in the source video, such as the pigeons, can become blurry after the
  edit when they move fast. All images are crops.}
  \label{fig:limitations}
\end{figure}

Objects that are small in the source video can become blurry after the edit when they move fast. \cref{fig:limitations} shows an example.

